\documentclass[10pt,twocolumn,letterpaper]{article}

\usepackage[pagenumbers]{cvpr} 

\usepackage{microtype}

\renewcommand{\paragraph}[1]{\vspace{.5em}\noindent\textbf{#1}}

\usepackage{multicol}
\usepackage{multirow}
\usepackage{makecell}
\usepackage[table,dvipsnames]{xcolor}

\definecolor{cvprblue}{rgb}{0.21,0.49,0.74}
\usepackage[pagebackref,breaklinks,colorlinks,allcolors=cvprblue]{hyperref}

\def\confName{CVPR}
\def\confYear{2027}

\title{Taxonomy-Guided Sparse Autoencoders for Biologically Meaningful Concepts}

\author{
Fangxun Liu$^{1}$ \quad Jianyang Gu$^{1}$ \quad Tsui-Wei Weng$^{2}$ \quad Wei-Lun Chao$^{3}$\\[0.5em]
$^{1}$The Ohio State University \quad $^{2}$University of California, San Diego \quad $^{3}$Boston University\\[0.5em]
{\tt\small \{liu.12122, gu.1220\}@osu.edu, lweng@ucsd.edu, chao209@bu.edu}
}

\begin{document}
\maketitle
\begin{abstract}
Biological traits provide a common basis for comparing organisms and understanding evolutionary and ecological relationships among Earth's millions of species. Yet extracting and characterizing these traits requires extensive expert effort. We investigate sparse autoencoders (SAEs) as a scalable approach to identifying candidate traits without predefined trait annotations. We find that conventional SAEs can learn inconsistent concepts and favor frequent or background patterns, leaving potentially informative traits poorly captured. We therefore propose to incorporate \textbf{taxonomy as weak supervision to guide SAE training}---taxonomy suggests which organisms should share concepts without prescribing what those concepts must represent. We implement this idea through \textbf{GroupTopK}, an activation function that encourages the learning of group-specific concepts. Applied to multiple SAE variants on iNaturalist 2021 animal images, GroupTopK learns substantially more taxon-associated latents than existing activation functions, especially for long-tail taxa. Experiments on non-living ImageNet categories further demonstrate \textbf{GroupTopK}'s applicability to guiding SAE learning beyond biology.
\end{abstract}

\section{Introduction}
\label{sec:intro}
\begin{figure*}[t]
\centering
\includegraphics[width=0.9\linewidth]{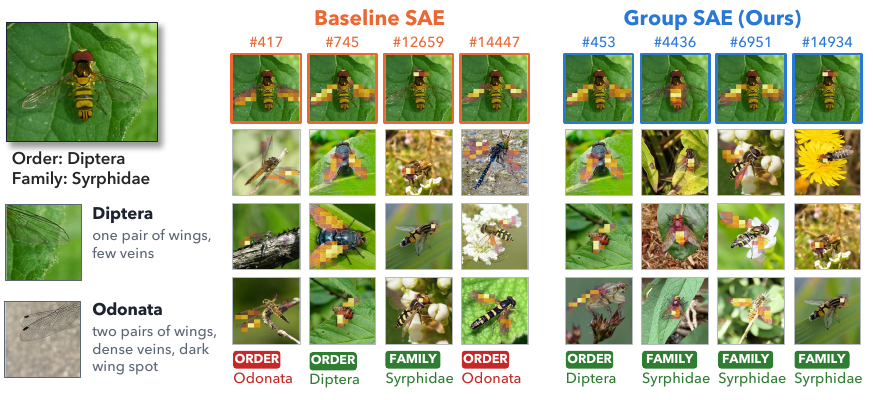}
\vspace{-12pt}
\caption{\textbf{Top activating latents} for a hover fly image in a baseline SAE and our proposed GroupTopK SAE, each shown by its activation on this image (top) and its top-activating images (below), with the associated taxon label. Two of the baseline's latents are associated with other orders, although the represented wings differ (left). In contrast, our discovered top concepts consistently associate with the correct group. Notably, three out of four are specific to the exact family.}
\vskip -5pt
\label{fig:vis_teaser}
\vspace{-4pt}
\end{figure*}

Life on Earth has diversified into millions of species, contributing to the planet's rich biodiversity. These species are \emph{not independent}---they are connected through shared evolutionary histories and the ecosystems they inhabit. These relationships are often reflected in \emph{traits} shared not only among individual organisms but also across groups of species~\cite{felsenstein2022phylogenies, blomberg2003testing}. Understanding these traits therefore provides a common basis for comparing species, characterizing ecosystems, and interpreting biological hierarchies. However, identifying and measuring traits traditionally requires extensive expert knowledge and effort~\cite{houle2010phenomics, lurig2021computer}. Many species have yet to be studied; even among those that have, subtle but potentially informative traits may be overlooked.

Computer vision offers a potentially scalable pathway for addressing this gap. Well-established techniques such as landmark detection~\cite{porto2020ml}, segmentation~\cite{lurig2022phenopype}, pose estimation~\cite{mathis2018deeplabcut, pereira2022sleap}, and feature extraction~\cite{stevens2024bioclip} enable automated analysis of biological images. Nevertheless, many of these methods rely on predefined targets or task-specific supervision, making it challenging to study traits that have not been specified or annotated in advance.

Sparse autoencoders (SAEs) provide a promising approach to this challenge. Through unsupervised learning with sparsity constraints, they can decompose dense image features into interpretable visual concepts~\cite{huben2024sparse, bricken2023monosemanticity, stevens2025sparse, pach2026sparse}. Shared across images, these concepts can serve as candidate traits comparable across organisms and potentially biologically meaningful. Paired with foundation models whose representations capture fine-grained differences between organisms~\cite{oquab2024dinov2, simeoni2025dinov3, stevens2024bioclip, gu2026bioclip2}, SAEs have the potential to support trait analysis at scale.


\textbf{In this paper, we investigate this potential.} We find that the very strength that makes SAEs promising---learning concepts without predefined targets---also contributes to several limitations. First, learned concepts can vary substantially across random seeds and latent dimensionalities (i.e., dictionary sizes)~\cite{paulo2026sparse,leask2025sparse}, and reliably capturing specific, known concepts remains challenging~\cite{wu2025axbench}. Second, reconstruction-based training tends to allocate SAE latents to frequent patterns in the training data, while underrepresenting rare ones~\cite{templeton2024scaling}. Yet for biodiversity images, \emph{frequency need not reflect biological relevance}: rare patterns may capture overlooked traits of biological interest, while frequent patterns can include background content unrelated to the organism. Identifying useful candidate traits therefore requires substantial inspection effort. 

\emph{How can we address this dilemma?} We propose to \textbf{introduce biological guidance into SAE training through \emph{weak supervision}}. Centuries of biological research have established a wealth of knowledge, including taxonomies that organize species into hierarchies of related groups~\cite{ruggiero2015higher}, spanning kingdom, phylum, class, order, family, genus, and species. These groupings provide a prior about which organisms may share visual characteristics, suggesting which images should share concepts. Taxonomy can therefore guide SAEs toward features that characterize biological groups, while leaving visual content to be learned from the images without predefined traits or trait annotations. Moreover, taxonomic labels are already available in many biodiversity image collections, including iNaturalist~\cite{van2021benchmarking}, allowing us to incorporate the guidance without additional manual labeling.

We propose \textbf{GroupTopK}, an activation function that incorporates taxonomy into SAE training on patch features. GroupTopK replaces TopK~\cite{makhzani2013k, gao2025scaling} or BatchTopK~\cite{bussmann2024batchtopk} to enforce sparsity, while remaining compatible with different SAE training objectives. Its key idea is to use taxonomic groups at multiple levels to guide the allocation of the active-latent budget within each training batch. For example, if images A and B belong to the same family, while image C belongs to a different family within the same order, A and B share a family-level group, while all three share order-, class-, and phylum-level groups. 
For each taxonomic group, GroupTopK identifies a set of shared latents and prioritizes their activation on informative patches, while allocating the remaining budget to individual latents. This encourages the learning of group-specific patterns without forcing all patches to share the same features.
GroupTopK also helps capture patterns associated with underrepresented taxa that might otherwise be overlooked. We note that GroupTopK is used only in training. At inference, per-patch TopK produces SAE features without requiring taxonomic labels.

We conduct extensive experiments applying GroupTopK to standard and Matryoshka SAEs~\cite{bussmann2025learning} trained on dense DINOv3 representations~\cite{simeoni2025dinov3} of iNaturalist 2021 animal images~\cite{van2021benchmarking}. Our results show that taxonomic guidance effectively shapes the concepts learned by SAEs. On both SAE variants, GroupTopK learns substantially more taxon-associated latents than TopK and BatchTopK and covers nearly three times as many families, the finest taxonomic level used in training\footnote{At the genus and species levels, a minibatch is less likely to contain multiple images from the same taxon, limiting cross-image group guidance at these finer levels.}. The largest gains occur for long-tail taxa: GroupTopK covers about six times as many long-tail families. We further apply GroupTopK to hierarchically organized non-living categories in ImageNet~\cite{deng2009imagenet}. It similarly yields more group-specific latents, suggesting that structured label knowledge can guide SAE learning beyond biology.

In summary, our contributions are threefold:
\begin{itemize}
\item We introduce \textbf{taxonomy-guided SAE training} to encourage the discovery of shared features that capture biologically meaningful patterns across taxonomic groups.
\item We develop \textbf{GroupTopK}, a sparsity-enforcing activation function that promotes group-specific feature sharing through adaptive latent allocation, while remaining compatible with different SAE architectures and requiring no taxonomic labels at inference.
\item We introduce a new evaluation protocol for \textbf{latent association with taxonomic groups}. Across two SAE variants and two activation baselines, GroupTopK consistently finds more group-specific latents and covers more groups, most strongly in the long tail.
\end{itemize}

\section{Related Work}
\label{sec:related}


\noindent\textbf{Sparse autoencoders.} Sparse Autoencoders (SAEs) have become a popular solution to polysemanticity in deep learning model interpretability. Early SAEs employ a ReLU activation coupled with an $L_1$ sparsity penalty~\cite{bricken2023monosemanticity, huben2024sparse}, which extracts interpretable, steerable concepts from large-scale models~\cite{templeton2024scaling}. Despite the success, $L_1$ regularization suffers from feature shrinkage. Subsequent architectures decouple sparsity from magnitude estimation via gated mechanisms~\cite{rajamanoharan2024improving} or discontinuous thresholds~\cite{rajamanoharan2024jumping}, while TopK SAEs~\cite{makhzani2013k, gao2025scaling} bypass penalty tuning by directly enforcing hard $L_0$ sparsity per sample. Building on this, BatchTopK SAE~\cite{bussmann2024batchtopk} further relaxes the per-sample $K$ constraint by selecting the top activations across a batch, enabling adaptive per-sample sparsity. Nevertheless, these architectures treat the dictionary as a flat, unstructured set of latents, leading to feature splitting and feature absorption~\cite{chanin2026absorption, leask2025sparse}. To impose a hierarchical structure, Matryoshka SAEs~\cite{bussmann2025learning, zaigrajew2025interpreting} train multiple nested dictionaries of increasing sizes. However, the nested structure of Matryoshka SAEs reflects reconstruction priority rather than a domain hierarchy such as a biological taxonomy. Inspired by group sparsity~\cite{bengio2009group, kim2010tree}, we further bridge this gap by using taxonomic groups at multiple levels to guide SAE training through the allocation of active latents.

\noindent\textbf{Concept extraction in vision models.} Extending sparse dictionary learning to vision models requires addressing the spatial structure of visual representations. Early concept extraction methods primarily decompose global image-level embeddings~\cite{bhalla2024interpreting}, lacking the spatial localization needed to ground fine-grained morphological traits. Concurrently, self-supervised Vision Transformers such as the DINO family~\cite{caron2021emerging, oquab2024dinov2, simeoni2025dinov3} have demonstrated rich dense patch representations that preserve fine-grained local semantics across images. Leveraging this property, recent works train SAEs directly on ViT patch tokens~\cite{stevens2025sparse, lim2025sparse, fel2025archetypal}, grounding interpretable visual concepts by localizing peak activation heatmaps onto distinct object parts.

\noindent\textbf{Fine-grained concept learning.} Fine-grained concept learning aims to move beyond coarse category labels by isolating the specific local parts or visual attributes that distinguish closely related subcategories. To achieve this, one prominent line of work employs Concept Bottleneck Models (CBMs) to map representations onto predefined, vision-language-aligned, or SAE-derived concept spaces~\cite{koh2020concept, oikarinen2023label, kulkarni2026interpretable}. Other approaches include learning localizable part prototypes for interpretable decision-making~\cite{chen2019looks, nauta2021neural} or selecting discriminative patch tokens directly via self-attention~\cite{he2022transfg}. When categories form a hierarchy, hierarchical representation learning encodes parent-child relations directly into the feature space via tree-structured supervision~\cite{bertinetto2020making, zhang2022use}. Extending to biology, foundation models like BioCLIP~\cite{stevens2024bioclip} and BioCLIP~2~\cite{gu2026bioclip2} leverage multi-level taxonomies to align visual representations with the tree of life.

\section{Method}
\label{sec:method}

\subsection{Background: Sparse Autoencoders}
\label{sec:method_background}

Sparse autoencoders project dense activations into a sparse latent space and reconstruct them, balancing reconstruction fidelity with latent sparsity~\cite{makhzani2013k, gao2025scaling}. Specifically, we extract dense activations from the patch tokens of an intermediate layer of a vision transformer. An SAE consists of an encoder and a decoder. Given a dense activation $\mathbf{x} \in \mathbb{R}^d$, the encoder and decoder are defined as:
\begin{equation}
    \mathbf{f}(\mathbf{x}) = \sigma(\mathbf{W}_\mathrm{enc} \mathbf{x} + \mathbf{b}_\mathrm{enc}),
\end{equation}
\begin{equation}
    \mathbf{\hat{x}} = \mathbf{W}_\mathrm{dec} \mathbf{f}(\mathbf{x}) + \mathbf{b}_\mathrm{dec},
\end{equation}
where $\mathbf{f}(\mathbf{x}) \in \mathbb{R}^n$ is the sparse latent representation ($n \gg d$), $\mathbf{\hat{x}} \in \mathbb{R}^d$ is the reconstructed input, $\mathbf{W}_\mathrm{enc} \in \mathbb{R}^{n \times d}$ is the encoder matrix, $\mathbf{b}_\mathrm{enc} \in \mathbb{R}^n$ is the encoder bias, $\mathbf{W}_\mathrm{dec} \in \mathbb{R}^{d \times n}$ is the decoder matrix, $\mathbf{b}_\mathrm{dec} \in \mathbb{R}^d$ is the decoder bias, and $\sigma$ is the activation function enforcing sparsity in $\mathbf{f}(\mathbf{x})$. $\mathbf{W}_\mathrm{enc} \mathbf{x} + \mathbf{b}_\mathrm{enc}$ is the pre-activation and is denoted as $\mathbf{h}$.

Two typical choices for the activation function $\sigma$ are TopK and BatchTopK. In TopK, $\sigma$ keeps the top $k$ values in $\mathbf{h}$ and zeros out the rest, enforcing exactly $k$ active latents per token~\cite{makhzani2013k}. In BatchTopK, $\sigma$ keeps the top $B \cdot k$ values across $B$ image patches in the whole batch, allocating more active latents to informative patches~\cite{bussmann2024batchtopk}.
These two activation functions rely solely on pre-activation values, and the latent aligned with specific taxa is uncontrolled.

\subsection{GroupTopK Activation}
\label{sec:method_GroupTopK}

\begin{figure*}
  \centering
  \includegraphics[width=\textwidth]{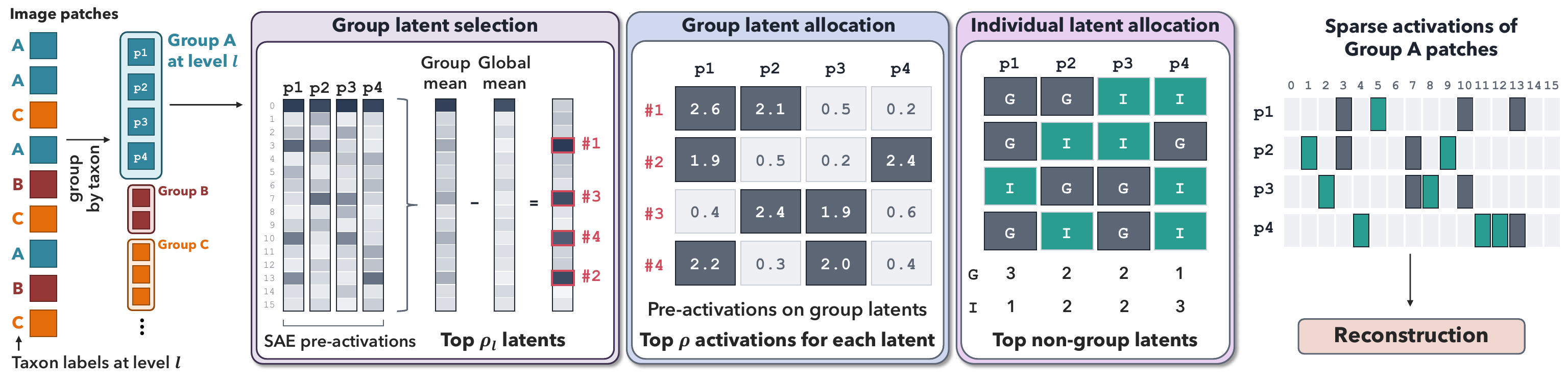}
  \vspace{-18pt}
  \caption{\textbf{GroupTopK framework}. Patches inherit their image's taxon at level $l$ and are grouped by taxon. \emph{Group latent selection}: each group selects the top $\rho_l$ latents by its mean pre-activation minus the global mean. \emph{Group latent allocation}: each group latent is activated on the top $\rho$ of the group's patches by its own pre-activation (dark cells). \emph{Individual latent allocation}: each patch fills its remaining slots with its own top latents to the budget $k$. Right: sparse activations (dark: group latents; teal: individual latents) used for reconstruction.}
  \label{fig:GroupTopK}
  \vspace{-8pt}
\end{figure*}

We propose \textbf{GroupTopK activation} to leverage taxonomic supervision in SAE training. The core idea is to encourage patches from the same taxonomic group to share activated SAE latents. More specifically, while keeping the number of activated latents of each patch fixed at $k$, we enforce sharing a portion of these latents with the corresponding group so that group latents can encode more biologically meaningful semantics. Importantly, not all image patches contain information relevant to their taxonomic groups. Background patches may exhibit little group-specific information. Therefore, instead of enforcing the same ratio across image patches, we dynamically assign a fraction of each patch's $k$ activated latents to \textbf{group latents} and the rest to \textbf{individual latents}. We only demand sharing on image patches with high activations on group latents. Thereby, an informative image patch might contribute to multiple group latents, while a background patch activates none.

We further exploit the hierarchical structure of biological taxonomy, where each image belongs to multiple nested groups. We consider four taxonomic levels: Phylum, Class, Order, and Family, where each group at level $l$ selects $\rho_l$ group latents. GroupTopK consists of three stages: \textbf{group latent selection}, \textbf{group latent allocation}, and \textbf{individual latent allocation}, as illustrated in \cref{fig:GroupTopK}.

\paragraph{Group latent selection.}
We first identify SAE latents that preferentially activate on patches from each group. Let $\mathbf{h}_p\in\mathbb{R}^n$ denote the SAE pre-activations of patch $p$, where $n$ is the dictionary size. For a group $g$ at taxonomic level $l$, let $\mathcal{P}_g$ denote its patches in the mini-batch. We compute the group-mean and global-mean pre-activations as
\begin{equation}
    \bar{\mathbf{h}}_g
    = \frac{1}{|\mathcal{P}_g|}
    \sum_{p\in\mathcal{P}_g}\mathbf{h}_p,
    \qquad
    \boldsymbol{\mu}
    = \frac{1}{|\mathcal{P}|}
    \sum_{p\in\mathcal{P}}\mathbf{h}_p,
\end{equation}
where $\mathcal{P}$ contains all patches in the mini-batch. Both means are smoothed using exponential moving averages (EMAs) across training batches to reduce batch sampling variance.

We measure the \textit{group specificity} of each latent through its mean-centered pre-activation, $\bar{\mathbf{h}}_g-\boldsymbol{\mu}$. This suppresses broadly activated features, including common background patterns, and favors group-specific features. We select the top $\rho_l$ dimensions according to this score:
\begin{equation}
    \mathcal{D}_g =
    \operatorname{TopIdx}_{\rho_l}
    \left(
        \bar{\mathbf{h}}_g-\boldsymbol{\mu};
        [n]\setminus\mathcal{D}_{\mathrm{anc}(g)}
    \right),
    \label{eq:group_selection}
\end{equation}
where $\operatorname{TopIdx}_m(\cdot;\mathcal{C})$ returns the indices of the $m$ largest values restricted to candidate set $\mathcal{C}$, and $\mathcal{D}_{\mathrm{anc}(g)}$ is the union of dimensions selected by the ancestors of $g$.

We perform selection from higher to lower taxonomic levels, preventing child groups from reusing their ancestors' group latents. Sibling groups may still share dimensions, allowing related taxa to capture common visual patterns.

\paragraph{Group latent allocation.}
After identifying group latents, we determine which patches should activate them. Instead of requiring every patch in group $g$ to activate all dimensions in $\mathcal{D}_g$, we allocate each group latent to the patches exhibiting its strongest pre-activations.
Specifically, for each $j\in\mathcal{D}_g$, we select
\begin{equation}
    \mathcal{T}_{g,j}
    = \operatorname{TopPatches}_{\rho|\mathcal{P}_g|}
    \left(
        \{h_{p,j}:p\in\mathcal{P}_g\}
    \right),
    \label{eq:group_allocation}
\end{equation}
where $\operatorname{TopPatches}_m$ returns the indices of the $m$ patches with the largest activations for the given latent, and $\rho$ is the average fraction of a patch's $k$ activated latents that are group latents. The group latents allocated to patch $p$ are then
\begin{equation}
    \mathcal{G}_p =
    \bigcup_{g:p\in\mathcal{P}_g}
    \{j\in\mathcal{D}_g:p\in\mathcal{T}_{g,j}\}.
    \label{eq:patch_group_allocation}
\end{equation}
This allocation allows the number of activated group latents to vary across patches. Patches with strong taxon-related patterns can activate multiple group latents, and vice versa.

\paragraph{Individual latent allocation.}
Finally, we allocate each patch's remaining activation budget to individual latents. After prioritizing its group activations $\mathcal{G}_p$, we select the remaining $k-|\mathcal{G}_p|$ dimensions from the latents not yet activated on $p$:
\begin{equation}
    \mathcal{I}_p =
    \operatorname{TopIdx}_{k-|\mathcal{G}_p|}
    \left(
        \mathbf{h}_p-\boldsymbol{\mu};
        [n]\setminus\mathcal{G}_p
    \right).
    \label{eq:individual_allocation}
\end{equation}
The final active dimensions are
$\mathcal{S}_p=\mathcal{G}_p\cup\mathcal{I}_p$,
with $|\mathcal{S}_p|=k$, and the active latents keep their pre-activation values $h_{p,j}$.
Filling the remaining budget with the strongest individual activations preserves patch-specific information while promoting the sharing of taxonomically informative features.

GroupTopK is particularly beneficial for long-tailed taxonomic groups, where underrepresented groups contribute fewer training samples and their distinctive visual patterns may be overlooked. By selecting group latents and allocating corresponding activations, GroupTopK encourages the preservation of features associated with rare taxa, even when frequent groups dominate the training data. 

\providecommand{\sd}[1]{{\scriptsize$\,\pm$#1}}
\begin{table*}[t]
\centering
\small
\setlength{\tabcolsep}{5pt}
\caption{\textbf{Evaluations of different sparse activations.} Standard metrics are measured on 20{,}000 validation images. \emph{FVU}: fraction of variance unexplained, in percent; \emph{Dead}: fraction of latents never active; \emph{Recovered}: fraction of the linear-probe accuracy lost by zero-ablating layer 22 that splicing in the reconstruction recovers. \textbf{Bold} marks the best of the three activations on each SAE type.}
\label{tab:exp_main_comparison}
\vspace{-4pt}
\resizebox{0.9\textwidth}{!}{
\begin{tabular}{@{}lcccccccc@{}}
\toprule
 & \multicolumn{5}{c}{Taxonomy} & \multicolumn{3}{c}{Standard SAE metrics} \\
\cmidrule(lr){2-6}\cmidrule(lr){7-9}
 \multirow{2}{*}{Activation} & \multirow{2}{*}{\makecell[l]{Taxon\\latents $\uparrow$}} & \multirow{2}{*}{\makecell[l]{Taxa\\covered $\uparrow$}} & \multirow{2}{*}{\makecell[l]{Family\\latents $\uparrow$}} & \multirow{2}{*}{\makecell[l]{Families\\covered (all) $\uparrow$}} & \multirow{2}{*}{\makecell[l]{Families\\covered (lt) $\uparrow$}} & \multirow{2}{*}{\makecell{FVU\\(\%) $\downarrow$}} & \multirow{2}{*}{\makecell{Dead\\(\%) $\downarrow$}} & \multirow{2}{*}{\makecell{Recovered\\(\%) $\uparrow$}} \\
 & & & & & & & & \\
\midrule
\rowcolor{lightgray}
\multicolumn{9}{l}{\textit{Standard SAE}} \\
TopK & 2655.4\sd{22.8} & 226.1\sd{3.3} & 386.7\sd{12.4} & 122.8\sd{4.7} & 26.3\sd{3.2} & 14.57\sd{0.01} & 4.1\sd{0.3} & 98.3\sd{0.1} \\
BatchTopK & 2628.5\sd{18.7} & 219.2\sd{3.6} & 368.8\sd{5.0} & 117.2\sd{1.6} & 23.7\sd{2.3} & \textbf{14.43}\sd{0.00} & 4.1\sd{0.0} & 98.5\sd{0.2} \\
GroupTopK (Ours) & \textbf{5366.4}\sd{17.8} & \textbf{470.1}\sd{8.3} & \textbf{1072.3}\sd{7.4} & \textbf{331.9}\sd{4.5} & \textbf{140.0}\sd{2.0} & 15.25\sd{0.01} & \textbf{0.0}\sd{0.0} & \textbf{99.0}\sd{0.1} \\
\addlinespace
\rowcolor{lightgray}
\multicolumn{9}{l}{\textit{Matryoshka SAE}} \\
TopK & 2735.8\sd{9.0} & 231.9\sd{7.2} & 403.4\sd{6.1} & 127.9\sd{6.6} & 27.0\sd{4.4} & 16.11\sd{0.02} & 3.5\sd{0.2} & 98.0\sd{0.1} \\
BatchTopK & 2590.4\sd{7.8} & 223.7\sd{4.3} & 367.3\sd{14.9} & 122.1\sd{1.4} & 24.3\sd{1.2} & \textbf{16.01}\sd{0.05} & 3.5\sd{0.2} & 98.1\sd{0.1} \\
GroupTopK (Ours) & \textbf{5643.7}\sd{2.7} & \textbf{484.8}\sd{6.8} & \textbf{1122.5}\sd{34.1} & \textbf{341.8}\sd{3.9} & \textbf{149.3}\sd{6.5} & 16.24\sd{0.05} & \textbf{0.0}\sd{0.0} & \textbf{98.8}\sd{0.1} \\
\addlinespace
\rowcolor{lightgray}
\multicolumn{9}{l}{\textit{Matryoshka SAE, baselines with twice the dictionary (32{,}768 latents)}} \\
TopK & 2859.9\sd{8.4} & 226.3\sd{1.1} & 385.4\sd{12.1} & 121.3\sd{3.2} & 23.0\sd{3.5} & 16.14\sd{0.01} & 5.0\sd{0.2} & 97.8\sd{0.2} \\
BatchTopK & 2682.7\sd{15.2} & 223.5\sd{3.8} & 372.9\sd{6.6} & 120.1\sd{5.1} & 24.3\sd{0.6} & 15.99\sd{0.02} & 4.9\sd{0.1} & 98.0\sd{0.1} \\
\bottomrule
\end{tabular}
}
\vspace{-4pt}
\end{table*}

\subsection{Evaluation Protocol}
\label{sec:evaluation_protocol_overview}

In experiments, we report the following metrics: \textbf{(1) Taxon latents}: The number of latents associated with a taxon. \textbf{(2) Taxa covered}: The number of taxa that have at least one associated latent. \textbf{(3) Family latents}: The number of latents associated with a family. \textbf{(4) Families covered (all)}: The number of families that have at least one associated latent. \textbf{(5) Families covered (lt)}: The number of long-tail families that have at least one associated latent. Long-tail families are those containing at most two species and no more than 600 total training images.
Identifying a latent as ``\textbf{associated with a specific taxon}'' requires meeting three criteria: (1) Its specificity to the target taxon exceeds a threshold that accounts for the taxon's prevalence within the parent group; (2) The latent-taxon association is reproducible across disjoint image sets; (3) Its activations must predominantly localize to the organism rather than the background. We list the detailed criteria for calculating these metrics in the Suppl.~\ref{sec:method_evaluation} and the statistical sensitivity analysis in Suppl.~\ref{sec:exp_evaluation}.

\section{Experiments}
\label{sec:exp}

\subsection{Experimental Setup}
\label{sec:exp_setup}

\paragraph{Data and models.} We use the Animalia subset of the iNaturalist 2021 training set~\cite{van2021benchmarking}, containing 1,448,093 images of 5,388 species. The taxonomy is used from phylum to family: 6 phyla, 27 classes, 152 orders, and 715 families. SAEs are trained on patch tokens of layer 22 of DINOv3 ViT-L/16 ($d = 1024$). We compare three activations, TopK, BatchTopK, and GroupTopK, on standard SAEs and Matryoshka SAEs; TopK and BatchTopK serve as baselines. All models have $n = 16{,}384$ latents and $k = 64$, use AuxK, and are trained for one epoch (370.7M tokens) with Adam (learning rate $2 \times 10^{-3}$, batch of 4,096 tokens). At each level, a group selects $\rho_l = (2, 5, 11, 45)$ group latents, and each group latent is activated on the top $\rho = 0.375$ of the group's patches, up to rounding. These settings are shared by both SAE types and datasets. Further details are in Suppl.~\ref{sec:implementation_details}.

\paragraph{Evaluation.} Models are evaluated with the protocol of Suppl.~\ref{sec:method_evaluation} on 538,800 training images (100 per species). Results are the mean $\pm$ standard deviation over three training seeds; ratios between models are computed per seed and then averaged. The full hyperparameter list and the justification for evaluation on training images are in Suppl.~\ref{sec:evaluation_details}.

\begin{figure*}
\centering
\includegraphics[width=0.98\linewidth]{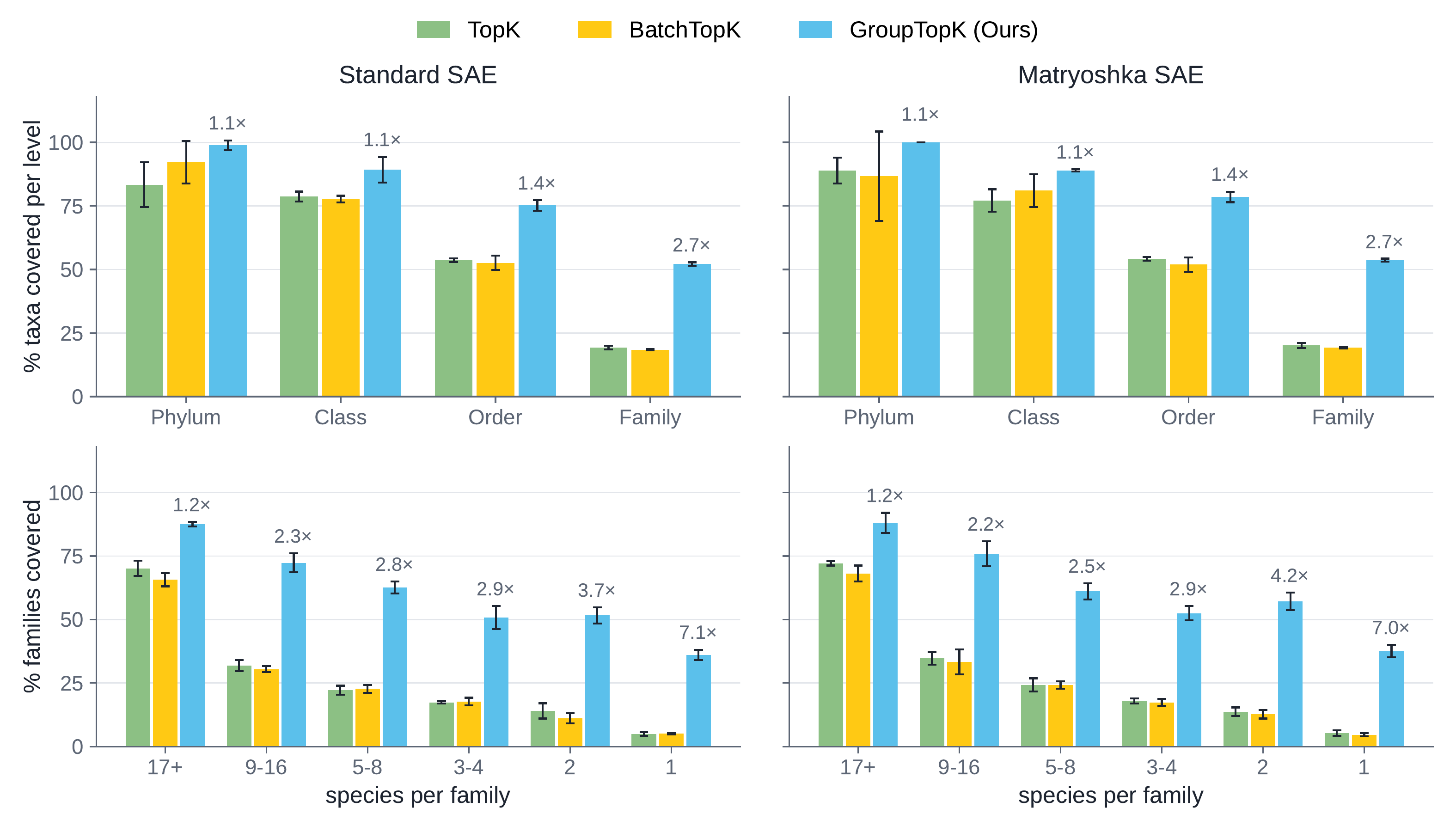}
\vspace{-14pt}
\caption{\textbf{Where GroupTopK adds coverage.} Left: standard SAEs; right: Matryoshka SAEs. Top: fraction of taxa covered at each level. Bottom: fraction of families covered, with families binned by their number of species. The number above each group is GroupTopK's coverage divided by that of the stronger baseline. The gain grows with taxonomic depth and is largest for the \textbf{long-tail families}.}
\label{fig:exp_main_comparison}
\vspace{-4pt}
\end{figure*}

\subsection{More Taxon Latents and Broader Coverage}
\label{sec:exp_main_comparison}

We compare three activations, TopK, BatchTopK, and GroupTopK, on standard and Matryoshka SAEs; all other settings are shared. \cref{tab:exp_main_comparison} reports the taxonomy metrics and standard SAE metrics of our evaluation protocol, and~\cref{fig:exp_main_comparison} breaks coverage down by taxonomic level and family size.

On both SAE types, GroupTopK finds 2.0--2.2 times as many taxon latents as either baseline and covers 2.1--2.2 times as many taxa. The gain is largest at family level, with 2.8--3.1 times as many family latents and 2.7--2.8 times as many families covered. The gain grows with depth (\cref{fig:exp_main_comparison}, top). The baselines already cover most phyla and classes, but GroupTopK raises order coverage from 52--54\% to 75--79\% and family coverage from 18--20\% to 52--54\%.

Most of the added coverage lies in the long tail (\cref{fig:exp_main_comparison}, bottom). Of the 344 families with at most two species, GroupTopK covers 5.4--6.2 times as many as baselines. For single-species families, GroupTopK covers 7.0--7.1 times as many as the stronger baseline. For families with 17 or more species, which the baselines already cover at 66--72\%, the ratio is only 1.2. Families with few species contribute few patches to the training data, so an SAE trained only to reconstruct rarely gives one a latent of its own. The taxonomy guidance captures these under-represented groups.

Doubling the baseline dictionary to 32,768 latents adds about 100 taxon latents but no more families covered ($-6.6 \pm 4.9$ for TopK and $-2.0 \pm 3.8$ for BatchTopK); GroupTopK at 16,384 latents still covers 2.8 times as many families, indicating that our method cannot be replicated merely by expanding the SAE capacity.

\subsection{Taxonomy or Grouping?}
\label{sec:exp_shuffled}

\providecommand{\sd}[1]{{\scriptsize$\,\pm$#1}}
\begin{table*}[t]
\centering
\small
\setlength{\tabcolsep}{4pt}
\caption{\textbf{Training on a shuffled taxonomy} on Matryoshka SAEs with 16{,}384 latents and $k=64$. The shuffled taxonomy gives every species the complete phylum-to-genus lineage of another species, so it remains a valid tree in which every taxon keeps its number of species, but the species grouped together are unrelated. We include two independent shuffles. }
\label{tab:exp_shuffled}
\vspace{-4pt}
\begin{tabular}{@{}lccccc@{}}
\toprule
 \multirow{2}{*}{Model}& \multirow{2}{*}{\makecell[l]{Taxon\\latents $\uparrow$}} & \multirow{2}{*}{\makecell[l]{Taxa\\covered $\uparrow$}} & \multirow{2}{*}{\makecell[l]{Family\\latents $\uparrow$}} & \multirow{2}{*}{\makecell[l]{Families\\covered (all) $\uparrow$}} & \multirow{2}{*}{\makecell[l]{Families\\covered (lt) $\uparrow$}} \\
& & & & & \\
\midrule
TopK & 2735.8\sd{9.0} & 231.9\sd{7.2} & 403.4\sd{6.1} & 127.9\sd{6.6} & 27.0\sd{4.4} \\
BatchTopK & 2590.4\sd{7.8} & 223.7\sd{4.3} & 367.3\sd{14.9} & 122.1\sd{1.4} & 24.3\sd{1.2} \\
\midrule
GroupTopK (Ours), shuffled taxonomy (draw 1) & 4729.6\sd{51.4} & 342.6\sd{5.7} & 849.4\sd{18.2} & 214.7\sd{7.0} & 65.3\sd{7.6} \\
GroupTopK (Ours), shuffled taxonomy (draw 2) & 4734.3\sd{15.3} & 346.3\sd{8.9} & 867.0\sd{8.9} & 218.3\sd{7.6} & 71.0\sd{5.6} \\
GroupTopK (Ours), true taxonomy & \textbf{5643.7}\sd{2.7} & \textbf{484.8}\sd{6.8} & \textbf{1122.5}\sd{34.1} & \textbf{341.8}\sd{3.9} & \textbf{149.3}\sd{6.5} \\
\bottomrule
\end{tabular}
\vspace{-4pt}
\end{table*}

GroupTopK could help simply because it forces groups of images to share latents, whatever the groups are. To separate its contribution from that of taxonomy, we train GroupTopK on a shuffled taxonomy in which every species takes the complete phylum-to-genus lineage of another species. The labels remain a valid tree and every taxon keeps its number of species, but the species grouped together are unrelated. We draw two independent shuffles and score every model against the true taxonomy (\cref{tab:exp_shuffled}).

Shuffled labels still beat both baselines, with 1.7 times as many taxon latents and 1.5 times taxa coverage, so grouping alone helps. Coverage, however, depends far more on the true taxonomy than the number of latents does. Shuffling removes 31\% of GroupTopK's gain in taxon latents over the stronger baseline but 55\% of its gain in taxa covered, and at the family level 37\% of the gain in family latents but 59\% of the gain in families covered. Grouping supplies latents, and the taxonomy decides which taxa they cover.

The dependence is strongest where~\cref{sec:exp_main_comparison} found the largest gains, i.e., long-tail families. Shuffling removes 67\% of the gain on long-tail families, indicating that a latent for a family with few training images emerges mostly when the model is told which images belong to it.

\providecommand{\sd}[1]{}
\begin{table*}
\renewcommand{\sd}[1]{{\tiny$\,\pm$#1}}
\centering
\small
\setlength{\tabcolsep}{2.8pt}
\caption{\textbf{Ablation of GroupTopK.} Every row changes one component of GroupTopK on the Matryoshka SAE (16{,}384 latents, $k=64$), and each change is trained in one job with the full method. \emph{$\Delta$}: fraction of GroupTopK's gain over the stronger baseline that the change removes, $(\text{full} - \text{ablated}) / (\text{full} - \text{stronger baseline})$, for family latents, families covered, and long-tail families covered. $^\dagger$Made on top of the last row, so individual latents are also ranked by $h$ and the loss includes that row's.}
\label{tab:exp_ablation}
\vspace{-4pt}
\resizebox{0.9\textwidth}{!}{
\begin{tabular}{@{}lcccccccc@{}}
\toprule
  \multirow{2}{*}{Model}& \multirow{2}{*}{\makecell[l]{Taxon\\latents $\uparrow$}} & \multirow{2}{*}{\makecell[l]{Taxa\\covered $\uparrow$}} & \multirow{2}{*}{\makecell[l]{Family\\latents $\uparrow$}} & \multirow{2}{*}{\makecell[l]{$\Delta$\\(\%) $\downarrow$}} & \multirow{2}{*}{\makecell[l]{Families\\covered (all) $\uparrow$}} & \multirow{2}{*}{\makecell[l]{$\Delta$\\(\%) $\downarrow$}} & \multirow{2}{*}{\makecell[l]{Families\\covered (lt) $\uparrow$}} & \multirow{2}{*}{\makecell[l]{$\Delta$\\(\%) $\downarrow$}} \\
 & & & & & & & & \\
\midrule
TopK & 2735.8\sd{9.0} & 231.9\sd{7.2} & 403.4\sd{6.1} & -- & 127.9\sd{6.6} & -- & 27.0\sd{4.4} & -- \\
BatchTopK & 2590.4\sd{7.8} & 223.7\sd{4.3} & 367.3\sd{14.9} & -- & 122.1\sd{1.4} & -- & 24.3\sd{1.2} & -- \\
\textbf{GroupTopK (Ours)} & 5613.6\sd{22.7} & 484.0\sd{3.8} & 1144.9\sd{13.5} & 0 & 342.8\sd{3.3} & 0 & 149.3\sd{2.1} & 0 \\
\addlinespace
\rowcolor{lightgray}
\multicolumn{9}{l}{\textit{Group latents}} \\
\quad No group latent selection ($\rho=0$) & 4414.1\sd{43.1} & 241.5\sd{2.6} & 535.0\sd{14.4} & 82\sd{2} & 132.6\sd{2.3} & 98\sd{2} & 27.7\sd{2.1} & 100\sd{2} \\
\quad No group latent allocation ($t=1$) & 4756.5\sd{10.8} & 330.5\sd{3.2} & 699.0\sd{5.9} & 60\sd{1} & 205.1\sd{6.3} & 64\sd{5} & 63.0\sd{4.4} & 71\sd{6} \\
\quad Uncentred group statistic$^\dagger$ & 2646.9\sd{32.0} & 228.6\sd{7.1} & 397.3\sd{6.1} & 101\sd{1} & 125.9\sd{5.0} & 101\sd{1} & 24.7\sd{1.5} & 102\sd{3} \\
\quad Batch means, not running means$^\dagger$ & 5503.3\sd{16.4} & 316.3\sd{5.3} & 906.7\sd{1.7} & 32\sd{2} & 192.1\sd{4.2} & 70\sd{2} & 49.7\sd{2.5} & 82\sd{2} \\
\addlinespace
\rowcolor{lightgray}
\multicolumn{9}{l}{\textit{Individual latents}} \\
\quad Ranked by $h$, not $h-\mu$ & 5755.5\sd{30.8} & 411.2\sd{1.4} & 1142.0\sd{15.5} & 0\sd{4} & 278.3\sd{3.3} & 30\sd{3} & 102.3\sd{4.9} & 39\sd{5} \\
\bottomrule
\end{tabular}
}
\vspace{-4pt}
\end{table*}

\subsection{Ablation Study}
\label{sec:exp_ablation}

We remove one component of GroupTopK at a time on the Matryoshka SAE (Table~\ref{tab:exp_ablation}). Each ablation is trained in one job with a run of the full method, and we report the fraction of GroupTopK's gain over the stronger baseline that is lost upon ablation, in family latents, families covered, and long-tail families covered.

Group latent selection is the source of the gain: without it ($\rho=0$), GroupTopK loses 82\%, 98\% and 100\% of the three gains. When every selected latent must fire on all patches of its taxon ($t=1$; Suppl.~\ref{sec:impl_hyperparameters}), a taxon selects fewer latents, and 60\%, 64\% and 71\% of the gains are lost. The two changes to the group statistic were made on top of ranking individual latents by $\mathbf{h}$. Beyond that row, an uncentred statistic removes all that remains of the three gains, because every taxon then selects the same globally strong latents. Batch means in place of running means also lose a large portion of the gains, because a batch holds only a few patches of most taxa.

Ranking individual latents by $\mathbf{h}$ instead of $\mathbf{h}-\boldsymbol{\mu}$ does not change the number of family latents but loses 30\% of the gain in families covered, and 39\% on long-tail families, so latents are largely duplicated in already-covered families. Across all ablations, every component protects coverage at least as much as it protects the number of latents.

\subsection{Sparse Linear Probing}
\label{sec:exp_probe}

\begin{figure}
\centering
\includegraphics[width=\linewidth]{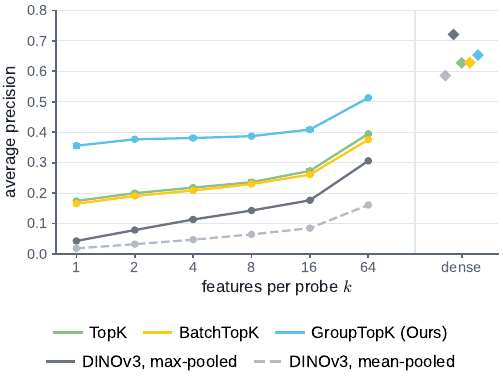}
\vspace{-18pt}
\caption{\textbf{Sparse probes at family level.} Average precision of a one-vs-rest probe that reads, for each family, the $k$ features whose means differ the most between its images and the rest; diamonds read all features (dense). SAEs are Matryoshka SAEs; DINOv3 features are the raw dimensions the SAEs are trained on, max- or mean-pooled over patches.}
\label{fig:exp_probe}
\vspace{-12pt}
\end{figure}

\begin{figure*}
\centering
\includegraphics[width=\linewidth]{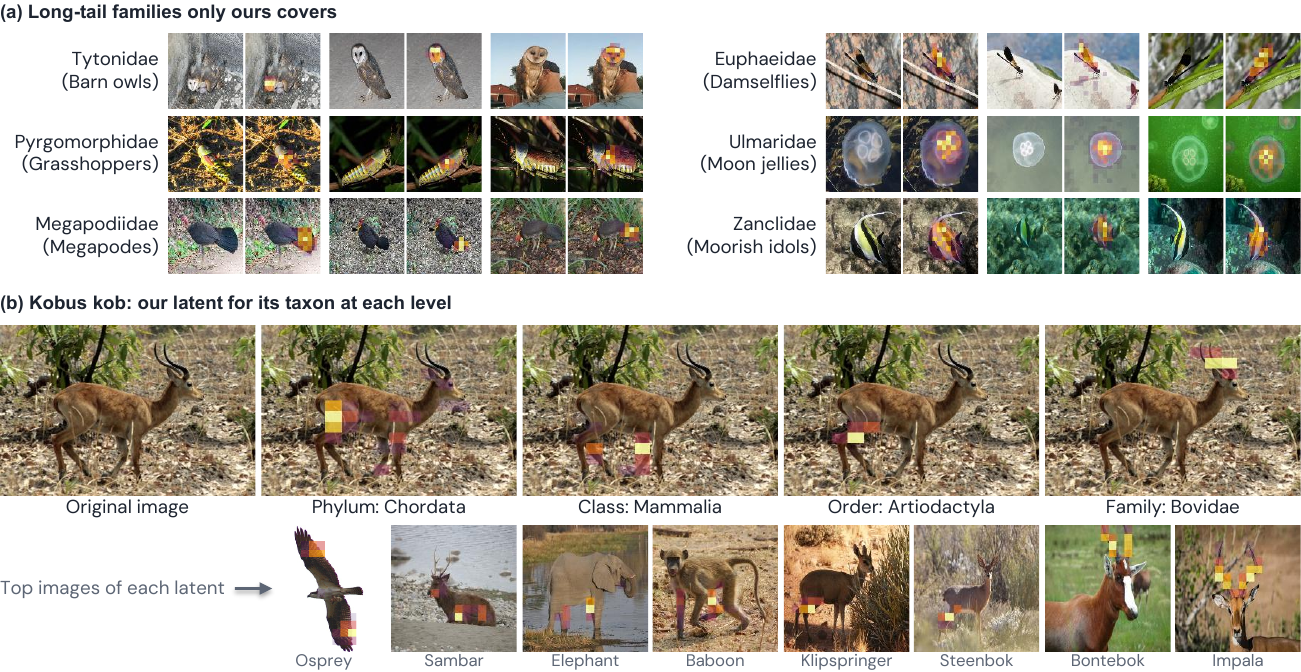}
\vspace{-12pt}
\caption{\textbf{What our latents respond to.} Latents of the Matryoshka SAE with GroupTopK; each image is shown beside the latent's activation. (a) Latents for long-tail families the baseline does not cover, each on its three top-activating images. (b) One image of a kob (\emph{Kobus kob}) and our latent for its taxon at each level; below each, two of that latent's top-activating images.}
\label{fig:vis_examples}
\vspace{-4pt}
\end{figure*}

As an independent check other than our evaluation protocol, we probe each family with the $k$ features whose means differ the most between its images and the rest, following SAEBench~\citep{karvonen2025saebench}, and compare SAE latents with the raw DINOv3 dimensions they are trained on (\cref{fig:exp_probe}). Probes are fitted on 70\% of the 538{,}800 images and evaluated on the remaining 30\%, split within every species.

A single GroupTopK latent reaches an average precision of 0.356 per family, against 0.165--0.174 for the baselines and 0.043 for the best single DINOv3 dimension. The probe also largely agrees with our protocol on which families are covered: when at least half of a single GroupTopK latent's 32 top-scoring held-out images come from one family, our protocol also covers that family in 94\% of cases.

The advantage lies in how the information is arranged, not in how much of it there is. As $k$ grows, the gap narrows, from about twice the baselines' average precision at $k=1$ to 1.3--1.4 times at $k=64$. With all features, the raw DINOv3 dimensions give the best probe (0.721), followed by GroupTopK (0.653) and the baselines (0.628--0.629). Every SAE loses some of the information in DINOv3; GroupTopK loses the least and places far more of it in single latents. Although GroupTopK saw the taxonomy during training, its dense probe improves on the baselines by only 4\%, so the labels did not add much class information but concentrated it in individual latents.

\subsection{Latent Visualization}
\label{sec:exp_visualization}

\cref{fig:vis_examples} shows latents of the Matryoshka SAE with GroupTopK at one training seed, each on its top-activating images. GroupTopK covers 116 long-tail families that the baseline does not cover at all. Their latents respond to a distinctive part of the animal, such as the facial disc of the barn owl and the four gonads of the moon jelly (\cref{fig:vis_examples}a). GroupTopK also gives a family more latents. For hover flies, the baseline learns one latent for its family; ours learns the same one and four more (two are shown), which respond to parts of the fly that the baseline's latent does not (\cref{fig:vis_teaser}).

\providecommand{\sd}[1]{}
\begin{table}
\renewcommand{\sd}[1]{{\tiny$\pm$#1}}
\centering
\footnotesize
\setlength{\tabcolsep}{2.4pt}
\caption{\textbf{BREEDS non-living ImageNet.} Matryoshka SAEs (16{,}384 latents, $k=64$) trained on the non-living subset of BREEDS and scored with the hierarchy L2, L3, L4 and ImageNet class (6, 16, 75 and 457 evaluable taxa). \emph{Taxon latents}: latents associated at any level. \emph{Class latents} and \emph{Classes covered}: latents associated at the class level, and classes with at least one. \emph{Per class}: class latents per covered class. \textbf{Bold} marks the best.}
\label{tab:exp_breeds}
\vspace{-4pt}
\resizebox{\columnwidth}{!}{%
\begin{tabular}{@{}lcccc@{}}
\toprule
\multirow{2}{*}{Activation} & \multirow{2}{*}{\makecell[l]{Taxon\\latents $\uparrow$}} & \multirow{2}{*}{\makecell[l]{Class\\latents $\uparrow$}} & \multirow{2}{*}{\makecell[l]{Classes\\covered $\uparrow$}} & \multirow{2}{*}{\makecell[l]{Per\\class $\uparrow$}} \\
 & & & & \\
\midrule
TopK & 4193.3\sd{8.5} & 1971.6\sd{22.5} & 433.3\sd{1.4} & 4.55\sd{0.07} \\
BatchTopK & 3870.8\sd{30.9} & 1787.3\sd{9.4} & 426.2\sd{0.2} & 4.19\sd{0.02} \\
GroupTopK (Ours) & \textbf{5990.9}\sd{3.5} & \textbf{3391.7}\sd{27.2} & \textbf{445.4}\sd{1.2} & \textbf{7.61}\sd{0.04} \\
\bottomrule
\end{tabular}}
\vspace{-6pt}
\end{table}

Across levels, the latents become more specific as the taxon narrows. On one image of a kob, our latent for each of its taxa responds to a different part (\cref{fig:vis_examples}b). The phylum latent marks the body and also fires on birds such as the osprey. The class latent marks the legs and also fires on elephants and baboons. The order latent marks the hind leg of small antelopes. The family latent marks the horns, the permanent structure that sets bovids apart from deer.

\subsection{Beyond Biology}
\label{sec:exp_breeds}

To test whether GroupTopK relies on a biological taxonomy, we train the same three Matryoshka SAEs on the non-living subset of BREEDS~\citep{santurkar2020breeds}, a four-level hierarchy over 481 ImageNet classes of objects (\cref{tab:exp_breeds}). Unlike Animalia, BREEDS is balanced, with about 1,300 training images per class, and the baselines already cover 93--95\% of the 457 evaluable classes. Coverage therefore has little room to grow, and GroupTopK raises it to 97.5\%.

GroupTopK finds 1.7--1.9 times as many class latents as the baselines, 7.6 per covered class against 4.2--4.6. Visualization in Suppl.~\ref{sec:more-qualitative} shows what the additional latents capture for one class. In general, on a long-tailed hierarchy, GroupTopK reaches taxa the baseline misses; on a balanced one, it gives each class more features.

\section{Conclusion}
\label{sec:conclusion}

We introduce taxonomy-guided SAE training to encourage the discovery of biologically meaningful visual concepts without predefined trait annotations. Our proposed GroupTopK activation incorporates hierarchical taxonomic knowledge through adaptive latent allocation, encouraging shared features across related organisms while preserving patch-specific information. Experiments demonstrate that GroupTopK consistently learns more taxon-associated latents and substantially improves taxonomic coverage, particularly for underrepresented taxa. Its effectiveness across SAE architectures and non-biological hierarchies further highlights the generality of this approach. These findings demonstrate the potential of incorporating structured domain knowledge into SAE training to support scalable concept discovery and scientific interpretation.

\section*{Acknowledgments}

This research is supported in part by grants from the NSF Imageomics Institute (OAC 2118240). The authors are grateful for the generous support of the computational resources from the Ohio Supercomputer Center.

{
    \small
    \bibliographystyle{ieeenat_fullname}
    \bibliography{main}
}

\clearpage
\setcounter{page}{1}
\maketitlesupplementary
\appendix

\section{Implementation Details}
\label{sec:implementation_details}

\subsection{Data and Features}
\label{sec:impl_data}

\paragraph{iNaturalist 2021.} We use the Animalia subset of the iNaturalist 2021 training set~\cite{van2021benchmarking}: 1,448,093 images of 5,388 species, labelled with 6 phyla, 27 classes, 152 orders, and 715 families. Every patch inherits the taxonomy of its image. The validation set (10 images per species) is used only for the standard SAE metrics and for the held-out analyses in Suppl.~\ref{sec:suppl_heldout}.

\paragraph{BREEDS.} For~\cref{sec:exp_breeds} we use the non-living subset of BREEDS~\citep{santurkar2020breeds}: 616,500 ImageNet training images of 481 classes under a four-level hierarchy, L2 (6 groups), L3 (16), L4 (78), and the ImageNet class (481). These four levels take the place of phylum, class, order, and family; every other setting is unchanged.

\paragraph{Features.} Images are encoded by DINOv3 ViT-L/16 pretrained on LVD-1689M~\cite{simeoni2025dinov3}. Each image is resized as a whole, without cropping, to the grid of $16 \times 16$-pixel patches with 256 patches whose aspect ratio is closest to the image's (256$\times$256 pixels for almost all photographs), and normalized with the ImageNet mean and standard deviation. We take the output of layer 22 of 24 ($d = 1024$) at the 256 patch tokens, discarding the class and register tokens. The activations are used as they are, without normalization.

\paragraph{Training stream.} Images are dealt in a random order, and the 256 patch tokens of each image enter a buffer of 262,144 tokens (64 batches); every batch of 4,096 tokens is drawn at random from the buffer, and training starts once the buffer is 90\% full. A batch therefore mixes tokens from about 900 images, a few patches from each. One epoch is 370,711,808 tokens (90,506 steps) on iNaturalist and 157,824,000 tokens on BREEDS.

\subsection{SAE Training}
\label{sec:impl_training}

\paragraph{Objectives.} GroupTopK changes only the activation $\sigma$, so it combines with any training objective. The standard SAE minimizes:
\begin{equation}
    \mathcal{L}(\mathbf{x}) = \lVert \mathbf{x} - \hat{\mathbf{x}} \rVert_2^2 + \alpha\, \mathcal{L}_\mathrm{aux},
\end{equation}
and the Matryoshka SAE~\cite{bussmann2025learning} averages the reconstruction error over nested prefixes of the dictionary:
\begin{equation}
    \mathcal{L}(\mathbf{x}) = \frac{1}{|\mathcal{M}|}\sum_{m \in \mathcal{M}} \big\lVert \mathbf{x} - (\mathbf{W}_\mathrm{dec}^{0:m} \mathbf{f}(\mathbf{x})^{0:m} + \mathbf{b}_\mathrm{dec}) \big\rVert_2^2 + \alpha\, \mathcal{L}_\mathrm{aux},
\end{equation}
where $\mathbf{W}_\mathrm{dec}^{0:m}\mathbf{f}(\mathbf{x})^{0:m}$ uses the first $m$ latents only. We use $|\mathcal{M}| = 4$ prefixes, $\mathcal{M} = \{m_1, m_2, m_3, n\}$, and, following~\cite{bussmann2025learning}, resample $m_1 < m_2 < m_3$ at every step without replacement from $\{1, \dots, n-1\}$ with probabilities given by a Pareto distribution of power 0.5, which favors short prefixes. The prefixes affect only the reconstruction loss; GroupTopK selects over the whole dictionary.

\paragraph{Auxiliary loss.} $\mathcal{L}_\mathrm{aux}$ is the AuxK loss~\cite{gao2025scaling}: a latent that has not been active for 10M consecutive training tokens is counted as dead, and the top 512 dead latents by pre-activation reconstruct the residual $\mathbf{x} - \hat{\mathbf{x}}$ (with gradient stopped), weighted by $\alpha = 1/32$.

\paragraph{Optimization.} Adam with learning rate $2 \times 10^{-3}$, a linear warm-up over the first 500 steps followed by cosine decay to zero over the epoch, batches of 4,096 tokens, and gradient-norm clipping at 1.0. Before every step the decoder columns are renormalized to unit norm, and the gradient components parallel to the decoder columns are removed. The encoder rows are initialized as a 0.8/0.2 blend of mean-centered training activations and Kaiming-uniform noise, and the decoder as the transpose of the encoder.

\paragraph{Seeds and compute.} We train three seeds (42, 43, 44); the seed sets the initialization and the data order. Deterministic GPU kernels are enabled. Models that are compared within one experiment, such as an ablation and the full method in~\cref{sec:exp_ablation}, are trained in the same job, so they read the same batches and differ only in the component under study. Training runs on one NVIDIA A100 GPU and takes about 4.6 hours for a single model with 16,384 latents; several models trained in one job share the data stream.

\subsection{Hyperparameters}
\label{sec:impl_hyperparameters}

\begin{table*}[t]
\centering
\footnotesize
\setlength{\tabcolsep}{4pt}
\caption{\textbf{Hyperparameters.} Shared by standard and Matryoshka SAEs. Per-level values are listed from the coarsest to the finest level.}
\label{tab:suppl_hyperparameters}
\begin{tabular}{@{}ll@{\hspace{2.5em}}ll@{}}
\toprule
\multicolumn{2}{@{}l}{\textit{All SAEs}} & \multicolumn{2}{@{}l@{}}{\textit{GroupTopK}} \\
\cmidrule(r{1.25em}){1-2} \cmidrule{3-4}
Features & DINOv3 ViT-L/16, layer 22, $d = 1024$ & Number of levels & 4 \\
Latents $n$ / active latents $k$ & 16{,}384 / 64 & Group fraction $\rho$ & 0.375 \\
Matryoshka prefixes & 4, Pareto-sampled each step (power 0.5) & Level budgets $k_l$ & $(2, 6, 11, 45)$ \\
Optimizer & Adam, learning rate $2 \times 10^{-3}$ & Average group latents $g_l$ & $(1, 2, 4, 17)$ \\
Learning-rate schedule & 500 warm-up steps, cosine decay & Selection multiplier $t$ & $8/3$ \\
Batch size / training length & 4{,}096 tokens / 1 epoch & Selected group latents $\rho_l$ & $(2, 5, 11, 45)$ \\
Gradient clipping & 1.0 & Patch fraction $g_l/\rho_l$ & $(0.50, 0.40, 0.36, 0.38)$ \\
AuxK & $k_\mathrm{aux} = 512$, $\alpha = 1/32$, dead after 10M tokens & EMA momentum ($\bar{\mathbf{h}}_g$, $\boldsymbol{\mu}$) & 0.99 \\
\bottomrule
\end{tabular}
\end{table*}

\cref{tab:suppl_hyperparameters} lists all hyperparameters. All SAEs have $n = 16{,}384$ latents and $k = 64$ active latents per patch. TopK keeps the $k$ largest pre-activations of each patch. BatchTopK keeps the $4{,}096\,k$ largest pre-activations of the batch; at inference it replaces this batch-level selection by an element-wise threshold, the running average (momentum 0.1) of the smallest activation kept in each training batch~\cite{bussmann2024batchtopk}.

We give the complete rule of GroupTopK used in all experiments. It has one free hyperparameter, the group fraction $\rho = 0.375$.

\paragraph{Budgets.} The budget $k$ is split over the four levels in proportion to weights $(1, 2, 4, 16)$ from phylum to family, giving level budgets $k_l = (2, 6, 11, 45)$ with $\sum_l k_l = k$. A fraction $\rho$ of each level budget goes to group latents: a patch activates on average $g_l = \max(1, \operatorname{round}(\rho\, k_l)) = (1, 2, 4, 17)$ group latents, so group latents take $\sum_l g_l = 24 = \rho k$ of its 64 active latents.

\paragraph{Group latent selection.} In~\cref{eq:group_selection}, each group at level $l$ selects $\rho_l$ group latents:
\begin{equation}
    \rho_l = \min\big(\operatorname{round}(t\, g_l),\, k_l\big), \quad t = 1/\rho.
\end{equation}
The multiplier $t$ makes a group select $t$ times as many group latents as each of its patches activates on average at that level, so each selected group latent is activated on only a $1/t$ fraction of the group's patches.

The group mean $\bar{\mathbf{h}}_g$ and the global mean $\boldsymbol{\mu}$ are exponential moving averages over training batches with momentum 0.99, updated with the current batch before use; a group's average is updated only in batches that contain it, and it starts from the first batch mean. Both are computed on the raw pre-activations.

\paragraph{Group latent allocation.} In~\cref{eq:group_allocation}, each selected group latent is activated on the top $g_l / \rho_l = (1/2, 2/5, 4/11, 17/45)$ fraction of the group's patches by its own pre-activation, rounded to the nearest number of patches and at least one. This fraction equals $\rho$ up to the rounding of $g_l$ and $\rho_l$ to integers, and lets the $\rho_l$ selected latents of a group give each of its patches $g_l$ activations on average. A patch receives at most $\rho_l \le k_l$ group latents at level $l$, hence $|\mathcal{G}_p| \le k$.

\paragraph{Individual latent allocation.} Each patch then fills its remaining $k - |\mathcal{G}_p|$ budget with individual latents ranked by $\mathbf{h}_p - \boldsymbol{\mu}$, so it keeps exactly $k$ active latents, which take their pre-activation values $h_{p,j}$.

\paragraph{Ablations.} In~\cref{tab:exp_ablation}, $\rho = 0$ selects no group latents, so all $k$ active latents are individual. $t = 1$ sets $\rho_l = g_l = (1, 2, 4, 17)$, so every selected group latent is activated on all patches of its group. ``Batch means'' sets the EMA momentum to 0, and the ``uncentred'' statistic ranks by $\bar{\mathbf{h}}_g$ alone.

\subsection{Inference}
\label{sec:impl_inference}

Taxonomy labels are used only in training. Every taxonomy metric, probe, and visualization encodes all models with the same label-free rule: the per-patch TopK on the raw pre-activations $\mathbf{h}$, keeping positive values. The standard SAE metrics in~\cref{tab:exp_main_comparison} instead use each model as it would be deployed without labels: TopK with its per-patch TopK, BatchTopK with its learned threshold, and GroupTopK with a per-patch TopK ranked by $\mathbf{h} - \boldsymbol{\mu}$, as its individual latent allocation ranks during training, while keeping the raw values $\mathbf{h}$.

\section{Evaluation Protocol}
\label{sec:evaluation_protocol}

\subsection{Protocol Design}
\label{sec:method_evaluation}

\begin{figure*}
  \centering
  \includegraphics[width=\linewidth]{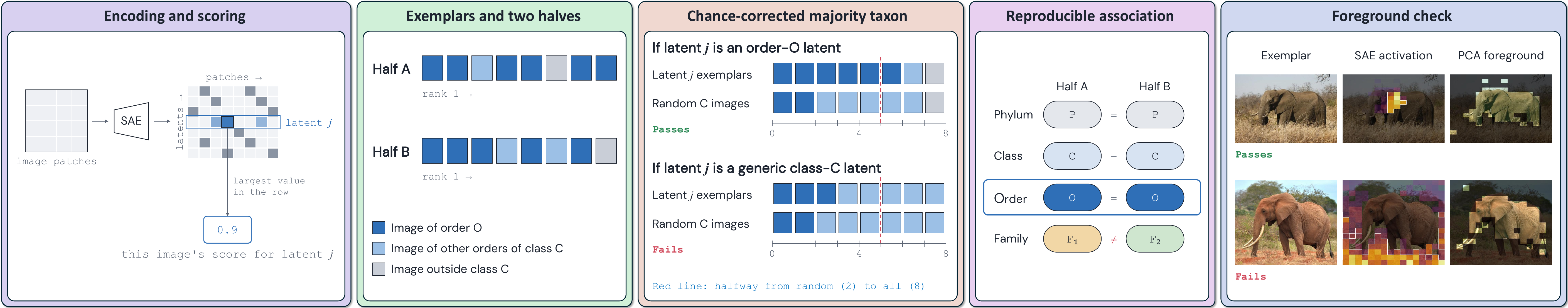}
  \caption{\textbf{Evaluation protocol}, illustrated for one latent $j$ with 8 exemplars per half. \emph{Encoding and scoring}: the SAE encodes the image patches without labels, and the image's score for latent $j$ is the largest activation of $j$ over its patches. \emph{Exemplars and two halves}: the evaluation images are divided into two disjoint halves, and the highest-scoring images in each half are the latent's exemplars, colored here by taxon. \emph{Chance-corrected majority taxon}: the proportion of exemplars from the most frequent order O is compared with the proportion expected among random images of its class C; the latent passes if it is at least halfway from that baseline to all exemplars (red line, $\kappa_g \ge 0.5$), which an order-O latent does and a latent responding to class C in general does not. \emph{Reproducible association}: the latent's level is the finest at which both halves select the same taxon, here order O. \emph{Foreground check}: the highlighted region of the latent's activation on each exemplar must lie mainly on the PCA foreground; an activation on the elephant passes, and one on the ground fails.}
  \label{fig:evaluation}
\end{figure*}


We develop a post-hoc protocol to characterize what each latent learns, particularly its association with a taxonomic group. We build on approaches that infer such associations from the labels of each latent's top-activating images~\cite{pach2026sparse,olson2025analyzing}, and introduce three criteria for reliable latent-taxon associations. First, association with a finer taxonomic group, such as a family within an order, requires its proportion among the top-activating images to exceed a chance baseline that accounts for its prevalence within the parent group. This reduces spurious associations with dominant groups arising from the long-tailed distribution of biological image collections. Second, the association must be reproducible across disjoint image sets, which we assess by randomly partitioning the image collection into two halves and requiring agreement on the associated taxon. Third, the latent's activations must predominantly localize to the organism rather than the background.

Taxonomic labels are withheld from the SAEs: every SAE encodes images with the same label-free rule, and the labels are used only to determine which taxon each top-activating image belongs to. All SAEs share the same evaluation images, splits, and thresholds. A latent that meets all three criteria is a \emph{taxon latent}, termed a phylum, class, order, or family latent by the level of its taxon, the same four levels used in training. \cref{fig:evaluation} illustrates the five steps below.

\paragraph{Encoding and scoring.} Every SAE encodes each patch with the label-free per-patch TopK, keeping positive pre-activation values (Suppl.~\ref{sec:impl_inference}). The score of an image for latent $j$ is the maximum activation of $j$ over the image's patches.

\paragraph{Exemplars and two halves.} The evaluation images are dealt at random into 10 folds of equal size. A split divides the folds into two disjoint halves of 5 folds each, and we use 5 random splits, shared by all SAEs. Within each half, the exemplars of latent $j$ are its $n_e = 32$ highest-scoring images. A latent is evaluable only if it activates on at least $n_e$ images in both halves.

\paragraph{Chance-corrected majority taxon.} Within each half and at each taxonomic level, we find the most frequent taxon $g$ among the exemplars of latent $j$, and its parent taxon $p$ at the level above. The proportion $q_g$ of exemplars belonging to $g$ must exceed a chance baseline that accounts for the prevalence of $g$ within $p$. If the exemplars in $p$ were drawn at random from the images of $p$, a proportion $\pi_{g\mid p}$ of them would belong to $g$, where $\pi_{g\mid p}$ is the proportion of $p$'s images in this half that belong to $g$; the baseline is therefore $b = q_p \cdot \pi_{g\mid p}$, with $q_p$ the proportion of exemplars belonging to $p$. We measure how far $q_g$ exceeds the baseline, normalized by the largest possible excess:
\begin{equation}
    \kappa_g = \frac{q_g - b}{1 - b}, \quad b = q_p \cdot \pi_{g\mid p},
\end{equation}
and latent $j$ passes at this level if $\kappa_g \ge \tau_{\text{spec}} = 0.5$; at phylum level, $p$ is the whole kingdom and $q_p = 1$. Since $b \ge 0$, a taxon that passes holds at least half of the exemplars, so it is the majority taxon. A latent responding to birds in general thus has $\kappa \approx 0$ at order level: it is associated with the class of birds rather than with any bird order. A taxon holding at least 90\% of its parent's images is nearly indistinguishable from its parent; such \emph{degenerate} taxa are not evaluated at their level.

\paragraph{Reproducible association.} The level of latent $j$ is the finest level at which both halves pass the majority step and select the same taxon. For example, if both halves agree from phylum to order but select different families, $j$ is an order latent. Selecting the most frequent taxon is itself a selection step, so a taxon can lead among the exemplars by chance; requiring the same taxon to emerge independently on disjoint images guards against this.

\paragraph{Foreground check.} To check whether the activations of latent $j$ fall on the organism, we identify foreground patches by projecting the raw DINOv3 patch features onto their first principal component (PC1); in each image, the 30\% of patches with the highest projections are foreground. Thresholding PC1 is an established unsupervised approach for foreground-background separation~\cite{oquab2024dinov2}. We fit the PCA direction once on the evaluation images, using 32 random patches from each of 2,000 random images, and orient it so that central patches project higher on average than border patches, consistent with the center-biased composition of iNaturalist photographs.

On each exemplar, the patches whose activation reaches at least 50\% of the image's maximum activation form the highlighted region, the part of a heatmap people notice first. $\text{peak\_fg}$ is the fraction of the activation within this region that falls on foreground patches. Latent $j$ passes if its $\text{peak\_fg}$, averaged over the 64 exemplars of both halves, is at least $\tau_{\text{fg}} = 0.5$. A fixed fraction of foreground patches does not depend on the scale of the projection, but it does not adapt to the size of the organism in each image; this mainly changes the number of taxon latents rather than the comparison between SAEs (Suppl.~\ref{sec:suppl_fg_fraction}).

In summary, latent $j$ is associated with taxon $g$ if it is evaluable in both halves, both halves select $g$ with $\kappa_g \ge 0.5$, $g$ is the finest such taxon, and its mean $\text{peak\_fg}$ is at least 0.5.

\subsection{Settings and Evaluation Images}
\label{sec:evaluation_details}

\begin{table}[t]
\centering
\footnotesize
\setlength{\tabcolsep}{4pt}
\caption{\textbf{Evaluation settings.} Shared by all SAEs.}
\label{tab:suppl_eval_hyperparameters}
\begin{tabular}{@{}ll@{}}
\toprule
Evaluation images & 538,800 (100 per species) \\
Encoding & per-patch TopK, $k = 64$ \\
Folds / splits & 10 / 5 \\
Exemplars per half $n_e$ & 32 \\
Specificity threshold $\tau_\text{spec}$ & 0.5 \\
Degenerate taxon & $\ge 90\%$ of its parent's images \\
Foreground patches & top 30\% by PC1 projection \\
PCA fit & 32 patches $\times$ 2,000 images \\
Highlighted region & $\ge 50\%$ of the maximum activation \\
Foreground threshold $\tau_\text{fg}$ & 0.5 \\
Majority for coverage by family size & 3 of 5 splits \\
\bottomrule
\end{tabular}
\end{table}

\paragraph{Settings.} \cref{tab:suppl_eval_hyperparameters} lists the settings of the protocol. The evaluation images are 538,800 iNaturalist 2021 training images, 100 per species for all 5,388 species, spaced evenly over each species' images. For each split we count taxon latents, family latents, and covered taxa, and report the mean over the 5 splits. Coverage by family size (\cref{fig:exp_main_comparison}, bottom) and long-tail families covered count a latent for a family if it is associated with that family on a majority (at least 3) of the 5 splits.

\paragraph{Evaluable taxa.} Since $\kappa_g \ge \tau_\text{spec}$ requires $q_g \ge \tau_\text{spec} / \big(1 - \pi_{g\mid p}(1 - \tau_\text{spec})\big)$, a taxon can be associated only if each half holds at least $n_e$ times this proportion of its images, 16 for a taxon that is small within its parent. With 100 images per species, every family has at least 100 evaluation images, about 50 per half, so the only taxa that cannot be evaluated are the degenerate ones. The evaluable taxa are 6 phyla, 26 classes, 145 orders, and 637 families, 814 in total. Coverage fractions are taken over these, and the long-tail families are the 344 evaluable families with at most two species.

\paragraph{Why training images.} We evaluate on training images for three reasons. First, the question is what the dictionary represents for the images it was trained to decompose, and prior work reads SAE latents on training images as well: PatchSAE computes its latent statistics on ImageNet training images~\cite{lim2025sparse}, and the top-activating images that Pach et al.~\cite{pach2026sparse} show to human raters are drawn from the ImageNet training set. The labels never enter the encoding, and every SAE was trained on the same images. Second, the protocol needs enough images of each taxon in each half. The iNaturalist 2021 validation set has only 10 images per species; at $n_e = 32$, only 207 of the 715 families are evaluable there, and no long-tail family. Third, the results hold on held-out images (Suppl.~\ref{sec:suppl_heldout}). Scored on the validation set with 8 exemplars per half, GroupTopK still covers 2.4 times as many families as BatchTopK on both SAE types, and every model scores the same on the validation images as on the same number of training images (194.5 against 195.3 families covered for Matryoshka + GroupTopK). When latents associated on training images are tested once on the validation images, about 80\% are reproduced for every SAE (79.9\% for GroupTopK and 82.1\% for BatchTopK on the Matryoshka SAE), so GroupTopK's latents are no more tied to the training images than the baselines' are, and GroupTopK keeps 2.8 times as many families with a reproduced latent.

\subsection{Protocol Validation}
\label{sec:exp_evaluation}

\providecommand{\sd}[1]{}
\begin{table*}[t]
\renewcommand{\sd}[1]{{\scriptsize$\,\pm$#1}}
\centering
\small
\setlength{\tabcolsep}{2.8pt}
\caption{\textbf{Validity of latent-taxon association rules.} Baseline is Matryoshka + BatchTopK and Ours is Matryoshka + GroupTopK. \emph{Purity} uses the proportion of the most frequent taxon among a latent's exemplars, and $\kappa$ is its chance-corrected version (Suppl.~\ref{sec:method_evaluation}). \emph{Spurious rate}: the number of latents a rule still associates with a taxon after taxonomy labels are permuted across images, as a percentage of the number it associates with the true labels. \emph{Split-half agreement}: the percentage of associations made on one half of the images that the disjoint half reproduces; a valid rule agrees with true labels and not with permuted ones. Rules that include split-half agreement enforce it. \emph{Advantage}: latents associated with a phylum or a family for Ours, divided by those for Baseline. \textbf{Bold} marks our full protocol.}
\label{tab:suppl_evaluation_rules}
\begin{tabular}{lcccccc@{\hspace{6pt}}cc}
\toprule
\multirow{3}{*}[-1ex]{Rule} & \multicolumn{2}{c}{Spurious rate} & \multicolumn{4}{c}{Split-half agreement (\%)} & \multicolumn{2}{c}{Advantage} \\
\cmidrule(lr){4-7}
 & \multicolumn{2}{c}{(\%) $\downarrow$} & \multicolumn{2}{c}{True labels $\uparrow$} & \multicolumn{2}{c}{Permuted labels $\downarrow$} & \multicolumn{2}{c}{(Ours / baseline)} \\
\cmidrule(lr){2-3}\cmidrule(lr){4-5}\cmidrule(lr){6-7}\cmidrule(lr){8-9}
 & Baseline & Ours & Baseline & Ours & Baseline & Ours & Phylum & Family \\
\midrule
\multicolumn{9}{l}{\textit{Prior rules}} \\
LCA depth~\cite{pach2026sparse} & 100.0\sd{0.0} & 100.0\sd{0.0} & 85.0\sd{0.2} & 75.9\sd{0.1} & 97.8\sd{0.0} & 97.7\sd{0.1} & 0.82\sd{0.02} & 3.52\sd{0.08} \\
LCH level~\cite{olson2025analyzing} & 100.0\sd{0.0} & 100.0\sd{0.0} & 91.3\sd{0.2} & 83.6\sd{0.3} & 100.0\sd{0.0} & 100.0\sd{0.0} & 2.64\sd{0.03} & 4.45\sd{0.18} \\
\addlinespace
\multicolumn{9}{l}{\textit{Our protocol, one component at a time}} \\
Purity & 93.8\sd{0.2} & 88.1\sd{0.3} & 67.5\sd{0.2} & 77.6\sd{0.1} & 50.8\sd{0.2} & 51.0\sd{0.5} & 0.99\sd{0.02} & 3.07\sd{0.11} \\
Chance-corrected purity ($\kappa$) & 0.0\sd{0.0} & 0.0\sd{0.0} & 75.5\sd{0.4} & 78.2\sd{0.3} & 0.0\sd{0.0} & 0.2\sd{0.3} & 2.53\sd{0.08} & 3.30\sd{0.20} \\
$\kappa$ + split-half & 0.0\sd{0.0} & 0.0\sd{0.0} & \multicolumn{4}{c}{\textit{enforced by the rule}} & 2.63\sd{0.07} & 3.34\sd{0.22} \\
\textbf{$\boldsymbol{\kappa}$ + split-half + foreground} & 0.0\sd{0.0} & 0.0\sd{0.0} & \multicolumn{4}{c}{\textit{enforced by the rule}} & 2.10\sd{0.09} & 3.06\sd{0.22} \\
\bottomrule
\end{tabular}
\end{table*}

We test whether the protocol reliably associates latents with taxa. We compare it with two prior level-assignment rules, LCA depth~\citep{pach2026sparse} and LCH level~\citep{olson2025analyzing}, and with versions of our protocol that add its components one at a time (\cref{tab:suppl_evaluation_rules}), on Matryoshka + BatchTopK (baseline) and Matryoshka + GroupTopK (ours). A valid rule should associate almost no latents when the taxonomy labels are permuted across images (\emph{spurious rate}), and its associations from one half of the images should be reproduced on the other half with true labels but not with permuted ones (\emph{split-half agreement}).

Prior rules fail both tests. LCA depth and LCH level have a spurious rate of 100\% on both models and agree across halves more often with permuted labels than with true ones: their assignments follow the label tree rather than the latents. Purity, the proportion of the most frequent taxon among a latent's exemplars without chance correction, is little better. These rules also disagree at phylum, where the advantage they report for our model ranges from 0.82 to 2.64. Correcting purity for chance removes all spurious associations, and split-half agreement further discards the 22--25\% of one-half associations that are not reproduced. The foreground check is conservative, lowering our advantage at family from 3.34 to 3.06. Under every rule, our family-level advantage stays between 3.06 and 4.45.

\begin{figure*}
\centering
\includegraphics[width=\linewidth]{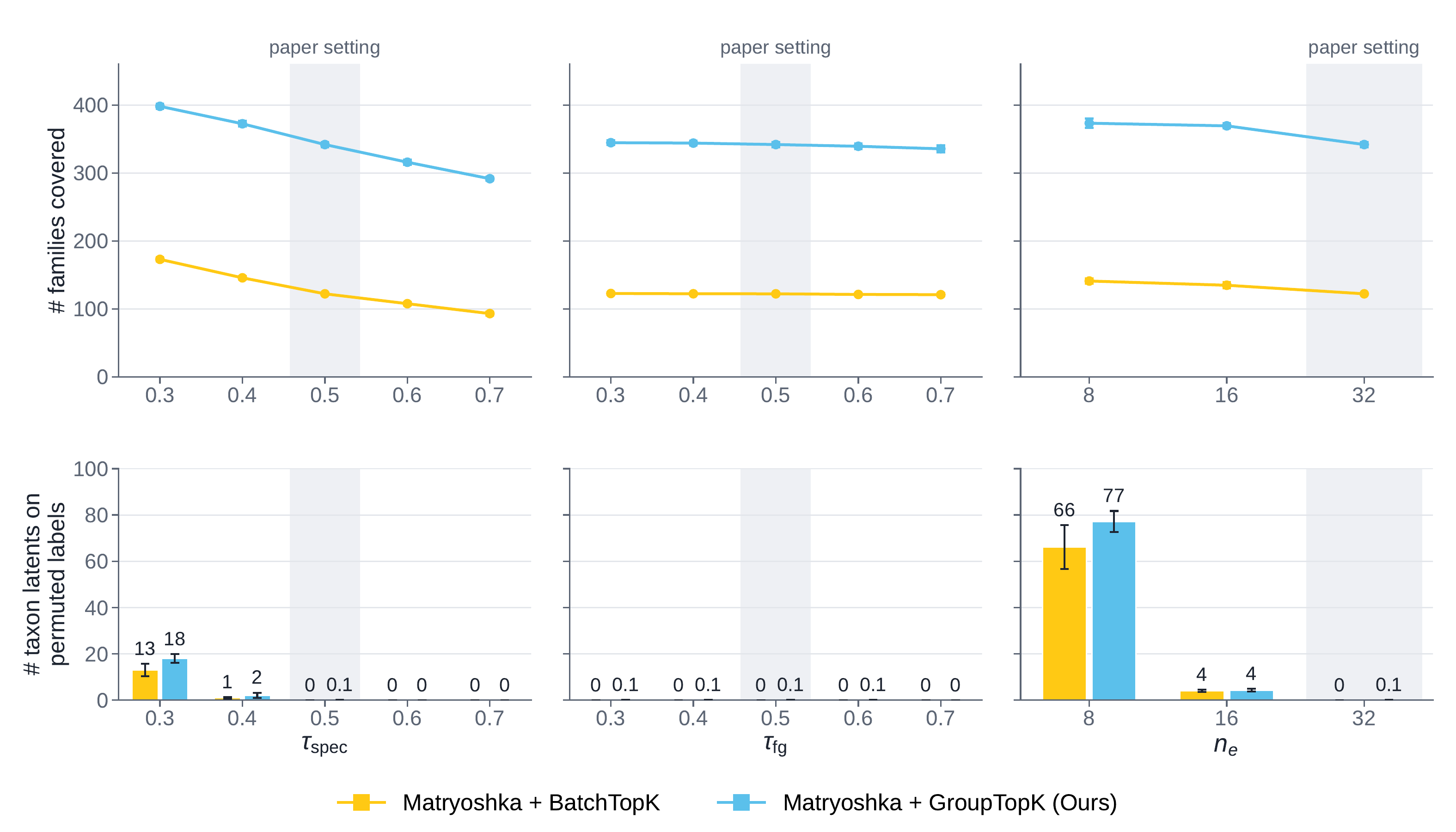}
\caption{\textbf{Threshold sensitivity.} Matryoshka SAEs with TopK, BatchTopK, and GroupTopK. One threshold of the protocol is moved at a time, with the others at our setting (shaded). Top: number of families covered. Bottom: number of latents still associated with a taxon after taxonomy labels are permuted across images. Our model covers more families at every setting, and settings looser than ours begin to associate latents with taxa on permuted labels.}
\label{fig:suppl_evaluation_thresholds}
\end{figure*}

The thresholds do not decide the result (\cref{fig:suppl_evaluation_thresholds}). Moving $\tau_\text{spec}$, $\tau_\text{fg}$, or $n_e$ one at a time keeps our advantage in families covered between 2.30 and 3.14, and the advantage grows as the specificity threshold becomes stricter. Settings looser than ours begin to associate latents with taxa on permuted labels, for example 77.2 latents with 8 exemplars per half, against at most 0.1 at our setting.

\subsection{Foreground Fraction}
\label{sec:suppl_fg_fraction}

\providecommand{\sd}[1]{}
\begin{table*}[t]
\renewcommand{\sd}[1]{{\tiny$\,\pm$#1}}
\centering
\footnotesize
\setlength{\tabcolsep}{3.5pt}
\caption{\textbf{Foreground fraction.} The foreground is the top fraction of each image's patches along PC1 (30\% in our protocol). \emph{Agreement with SAM~3}: on the 2{,}347 of 2{,}988 class-stratified evaluation images in which SAM~3 finds an animal, a patch is an organism patch if at least half of it lies inside SAM~3's mask; \emph{Recall} is the fraction of organism patches inside the foreground, and \emph{Precision} the fraction of foreground patches that are organism patches. \emph{Taxon latents}: Matryoshka + GroupTopK. \emph{Families covered}: GroupTopK over BatchTopK on each SAE type. A latent whose highlighted region falls at random has an expected $\text{peak\_fg}$ equal to the fraction, so our setting, $\tau_\text{fg} = 0.5$ at 30\%, is $0.5/0.3 \approx 1.67$ times this chance level. $\tau_\text{fg}$ is either kept at 0.5 or scaled to $1.67$ times the fraction to keep this ratio.}
\label{tab:suppl_fg_fraction}
\begin{tabular}{@{}cccc@{\hspace{10pt}}ccc@{\hspace{10pt}}ccc@{}}
\toprule
\multirow{3}{*}[-1ex]{Fraction} & \multicolumn{3}{c}{\multirow{2}{*}[-0.5ex]{Agreement with SAM 3}} & \multicolumn{3}{c}{$\tau_\text{fg} = 0.5$} & \multicolumn{3}{c}{$\tau_\text{fg} = 1.67 \times$ fraction} \\
\cmidrule(lr){5-7}\cmidrule(l){8-10}
 & & & & Taxon & \multicolumn{2}{c}{Families covered (ratio)} & Taxon & \multicolumn{2}{c}{Families covered (ratio)} \\
\cmidrule(lr){2-4}\cmidrule(lr){6-7}\cmidrule(l){9-10}
 & IoU & Recall & Precision & latents & Standard & Matryoshka & latents & Standard & Matryoshka \\
\midrule
10\% & 0.39 & 0.68 & 0.64 & 1818\sd{16} & 2.84\sd{0.06} & 2.90\sd{0.08} & 4278\sd{47} & 2.82\sd{0.04} & 2.82\sd{0.06} \\
20\% & 0.39 & 0.85 & 0.49 & 3570\sd{24} & 2.80\sd{0.03} & 2.80\sd{0.06} & 5289\sd{13} & 2.83\sd{0.04} & 2.81\sd{0.05} \\
\textbf{30\%} & 0.35 & 0.91 & 0.40 & 5644\sd{3} & 2.83\sd{0.04} & 2.80\sd{0.05} & 5644\sd{3} & 2.83\sd{0.04} & 2.80\sd{0.05} \\
40\% & 0.30 & 0.95 & 0.33 & 7562\sd{46} & 2.84\sd{0.03} & 2.81\sd{0.07} & 5667\sd{8} & 2.83\sd{0.04} & 2.80\sd{0.05} \\
50\% & 0.26 & 0.97 & 0.28 & 8856\sd{46} & 2.85\sd{0.02} & 2.82\sd{0.06} & 5002\sd{12} & 2.82\sd{0.04} & 2.79\sd{0.05} \\
\bottomrule
\end{tabular}
\end{table*}

The foreground check takes the 30\% of each image's patches with the highest PC1 projections as foreground (Suppl.~\ref{sec:method_evaluation}). We test how well this foreground matches the organism, and whether the fraction affects the comparison between SAEs (\cref{tab:suppl_fg_fraction}).

\paragraph{Agreement with organism masks.} We compare the foreground with organism masks from SAM~3, prompted with ``animal'' and with common names for each image's class, such as ``insect'' or ``bird'', on 2,988 evaluation images stratified by class. SAM~3 finds an animal in 2,347 of them, and a patch counts as part of the organism if at least half of it lies inside the mask. The organism covers a median of 10\% of the patch grid (interquartile range 4--21\%), so most photographs show a small organism. The 30\% foreground contains 91\% of the organism's patches, with a precision of 0.40: it keeps nearly the whole organism together with some of the surrounding background. Smaller fractions match the organism more tightly (IoU 0.39 at 10--20\% against 0.35 at 30\%) but miss more of it (recall 0.68--0.85). Since the check asks whether a latent's highlighted region lies on the foreground, a foreground that keeps nearly the whole organism rarely rejects latents that respond to it, at the cost of accepting some that respond next to it.

\paragraph{Effect on the comparison.} We vary the fraction from 10\% to 50\%. A latent whose highlighted region falls at random has an expected $\text{peak\_fg}$ equal to the fraction, so our setting, $\tau_\text{fg} = 0.5$ at 30\%, is about $0.5 / 0.3 \approx 1.67$ times this chance level; we either keep $\tau_\text{fg} = 0.5$ or scale it to 1.67 times the fraction, which keeps the check equally strict at every fraction. With $\tau_\text{fg}$ fixed, the number of taxon latents of Matryoshka + GroupTopK ranges from 1,818 to 8,856, as the check becomes harder or easier to pass; with $\tau_\text{fg}$ scaled, it stays between 4,278 and 5,667. Yet in every setting GroupTopK covers 2.79--2.90 times as many families as BatchTopK on both SAE types, and 5.9--6.4 times as many long-tail families. The fraction changes how many latents pass the foreground check, not the comparison between SAEs.

\section{More Quantitative Results}
\label{sec:more-quantitative}

\subsection{Held-out Images}
\label{sec:suppl_heldout}

\providecommand{\sd}[1]{}
\begin{table*}[t]
\renewcommand{\sd}[1]{{\tiny$\,\pm$#1}}
\centering
\footnotesize
\setlength{\tabcolsep}{2.8pt}
\caption{\textbf{Results on held-out images.} All SAEs are scored on the 53{,}880 Animalia images of the iNaturalist 2021 validation set (10 per species), which no SAE was trained on. \emph{Families covered}: our protocol run on the validation images with $n_e$ exemplars per half (evaluable families in brackets); \emph{train} runs it on 10 training images per species, the same number, as a control. \emph{Reproduced}: latents associated on the evaluation images (Suppl.~\ref{sec:evaluation_details}) whose 8 top-scoring validation images pass the same association test for the same taxon, as a percentage, and the families and long-tail families that keep at least one reproduced latent. \emph{Probe}: the sparse probe of~\cref{sec:exp_probe} fitted on 30 training images per species and evaluated on the validation images, with average precision at $k = 1$ and the families whose 8 top-scoring images are at least half the family, of 637. \textbf{Bold} marks the best of the three activations on each SAE type.}
\label{tab:suppl_heldout}
\begin{tabular}{@{}lcccc@{\hspace{6pt}}ccc@{\hspace{6pt}}cc@{}}
\toprule
\multirow{3}{*}[-1ex]{Activation} & \multicolumn{4}{c}{Families covered $\uparrow$} & \multicolumn{3}{c}{Reproduced on validation images $\uparrow$} & \multicolumn{2}{c}{Probe on validation images $\uparrow$} \\
\cmidrule(lr){2-5}\cmidrule(lr){6-8}\cmidrule(l){9-10}
 & \multicolumn{2}{c}{$n_e = 8$ (454)} & $n_e = 16$ & $n_e = 32$ & Latents & Families & Families & AP & Families \\
 & val & train & (335) & (207) & (\%) & (all) & (lt) & ($k=1$) & ($k=1$) \\
\midrule
\multicolumn{10}{@{}l}{\textit{Standard SAE}} \\
TopK & 79.9\sd{1.2} & 82.0\sd{2.3} & 64.5\sd{0.1} & 45.8\sd{1.1} & 81.5\sd{0.6} & 111.5\sd{3.4} & 23.1\sd{2.7} & 0.171\sd{0.004} & 124.3\sd{4.0} \\
BatchTopK & 80.5\sd{1.7} & 81.1\sd{0.6} & 65.4\sd{2.0} & 48.1\sd{1.9} & \textbf{81.8}\sd{0.3} & 108.5\sd{0.9} & 20.2\sd{1.3} & 0.163\sd{0.001} & 122.0\sd{1.0} \\
GroupTopK (Ours) & \textbf{189.1}\sd{4.1} & \textbf{192.7}\sd{2.7} & \textbf{135.7}\sd{1.0} & \textbf{88.9}\sd{2.2} & 80.3\sd{0.2} & \textbf{307.4}\sd{4.2} & \textbf{122.3}\sd{2.1} & \textbf{0.328}\sd{0.006} & \textbf{281.0}\sd{9.5} \\
\addlinespace
\multicolumn{10}{@{}l}{\textit{Matryoshka SAE}} \\
TopK & 86.6\sd{1.6} & 88.1\sd{1.3} & 69.5\sd{0.5} & 49.3\sd{0.6} & 82.0\sd{0.4} & 119.1\sd{6.2} & 23.4\sd{3.6} & 0.178\sd{0.003} & 132.3\sd{7.0} \\
BatchTopK & 81.1\sd{1.1} & 81.9\sd{2.7} & 64.7\sd{1.8} & 48.7\sd{1.5} & \textbf{82.1}\sd{0.7} & 111.9\sd{1.6} & 20.9\sd{0.6} & 0.167\sd{0.002} & 122.7\sd{4.6} \\
GroupTopK (Ours) & \textbf{194.5}\sd{4.6} & \textbf{195.3}\sd{5.6} & \textbf{139.2}\sd{1.0} & \textbf{92.3}\sd{0.6} & 79.9\sd{0.7} & \textbf{313.6}\sd{1.9} & \textbf{125.5}\sd{4.1} & \textbf{0.357}\sd{0.005} & \textbf{308.0}\sd{7.0} \\
\bottomrule
\end{tabular}
\end{table*}

All results in the paper are measured on training images (Suppl.~\ref{sec:evaluation_details}). Here we test whether they hold on the 53,880 Animalia images of the iNaturalist 2021 validation set, which no SAE was trained on (\cref{tab:suppl_heldout}). The validation set has only 10 images per species, so we run our protocol with fewer exemplars per half: 454 families are evaluable with $n_e = 8$, 335 with $n_e = 16$, and 207 with $n_e = 32$, and most long-tail families are not evaluable at any of them. To separate the effect of unseen images from that of the smaller sample, we also run the protocol on 10 training images per species.

\paragraph{Scoring on validation images.} GroupTopK covers 2.35--2.40 times as many families as BatchTopK with $n_e = 8$, 2.08--2.15 times with $n_e = 16$, and 1.85--1.90 times with $n_e = 32$. The ratio decreases as $n_e$ grows because fewer and larger families remain evaluable, where the baselines are already stronger (\cref{fig:exp_main_comparison}). The validation images give the same results as the same number of training images: for every model, families covered on the validation images are within 4 of those on the training images (e.g., 194.5 against 195.3 for Matryoshka + GroupTopK and 81.1 against 81.9 for Matryoshka + BatchTopK), so scoring images the SAE was trained on does not inflate the result. With only 8 exemplars per half, 51--79 latents per model are associated on permuted labels, as on the training images (Suppl.~\ref{sec:exp_evaluation}); with $n_e = 16$, this falls to 2--4.

\paragraph{Reproducing associations on validation images.} We also test each latent associated on the evaluation images once on the validation images: its 8 top-scoring validation images must pass the same association test for the same taxon. About 80\% of associated latents are reproduced for every SAE, 79.9--80.3\% for GroupTopK and 81.5--82.1\% for the baselines. The same test on 10 training images per species reproduces 81.6\% and 83.7--83.9\%, so moving to unseen images costs every model about 2 points, and GroupTopK's associations are no more tied to the training images than the baselines'. GroupTopK keeps a reproduced latent for 307--314 families, 2.8 times as many as BatchTopK, and for 122--126 long-tail families, 6.0 times as many.

\paragraph{Sparse probing on validation images.} We fit the probe of~\cref{sec:exp_probe} on 30 training images per species and evaluate it on the validation images. A single GroupTopK latent reaches an average precision of 0.328--0.357 per family, about twice the 0.163--0.178 of the baselines, and its 8 top-scoring images are at least half the family for 281--308 families, against 122--132. These values match those on held-out training images in~\cref{sec:exp_probe}. With all features, the raw DINOv3 dimensions again give the best probe (0.698), and GroupTopK (0.636) remains close to the baselines (0.608--0.633).

\subsection{Class-Reweighted Sampling}
\label{sec:suppl_reweighting}

\providecommand{\sd}[1]{}
\begin{table*}[t]
\renewcommand{\sd}[1]{{\tiny$\,\pm$#1}}
\centering
\footnotesize
\setlength{\tabcolsep}{2.8pt}
\caption{\textbf{Class-reweighted sampling.} Matryoshka SAEs trained on the natural distribution of iNaturalist images or on a family-reweighted one, in which each image is drawn with probability proportional to $n^{-1/2}$ (sqrt) or $n^{-1}$ (balanced), $n$ being the number of training images of its family, for the same number of training tokens. \emph{Images}: distinct training images used in the epoch. \emph{Families covered}: all families, long-tail families (at most two species), and the other families. \emph{Reproduced}: families that keep a latent reproduced on the validation images (Suppl.~\ref{sec:suppl_heldout}). FVU and dead latents are measured on 20{,}000 validation images, which keep the natural distribution.}
\label{tab:suppl_reweighting}
\begin{tabular}{@{}llcccccccc@{\hspace{8pt}}cc@{}}
\toprule
\multirow{2}{*}[-0.5ex]{Activation} & \multirow{2}{*}[-0.5ex]{Sampling} & \multirow{2}{*}[-0.5ex]{Images} & Taxon & Family & \multicolumn{3}{c}{Families covered $\uparrow$} & Reproduced & FVU & Dead \\
\cmidrule(lr){6-8}
 & & & latents $\uparrow$ & latents $\uparrow$ & All & Long-tail & Other & families $\uparrow$ & (\%) $\downarrow$ & (\%) $\downarrow$ \\
\midrule
TopK & natural & 100\% & 2736\sd{9} & 403.4\sd{6.1} & 127.9\sd{6.6} & 27.0\sd{4.4} & 101.0\sd{2.0} & 119.1\sd{6.2} & 16.11\sd{0.02} & 3.50\sd{0.16} \\
 & sqrt & 53\% & 2835\sd{12} & 376.5\sd{4.3} & 167.0\sd{5.4} & 57.3\sd{5.0} & 109.3\sd{3.1} & 150.1\sd{4.1} & 16.13\sd{0.03} & 2.88\sd{0.15} \\
 & balanced & 36\% & 2940\sd{12} & 417.7\sd{3.0} & 203.6\sd{3.2} & 101.0\sd{4.0} & 103.0\sd{2.6} & 183.9\sd{8.0} & 16.39\sd{0.02} & 1.95\sd{0.08} \\
\addlinespace
BatchTopK & natural & 100\% & 2590\sd{8} & 367.3\sd{14.9} & 122.1\sd{1.4} & 24.3\sd{1.2} & 97.0\sd{1.0} & 111.9\sd{1.6} & 16.01\sd{0.05} & 3.46\sd{0.16} \\
 & sqrt & 53\% & 2650\sd{15} & 344.1\sd{12.0} & 152.9\sd{4.5} & 51.7\sd{4.7} & 101.7\sd{1.5} & 137.3\sd{5.5} & 16.13\sd{0.02} & 2.75\sd{0.05} \\
 & balanced & 36\% & 2754\sd{17} & 366.8\sd{11.5} & 179.7\sd{5.7} & 82.3\sd{1.5} & 97.3\sd{4.6} & 157.8\sd{6.2} & 16.35\sd{0.04} & 1.74\sd{0.16} \\
\addlinespace
GroupTopK (Ours) & natural & 100\% & 5644\sd{3} & 1122.5\sd{34.1} & 341.8\sd{3.9} & 149.3\sd{6.5} & 194.3\sd{4.0} & 313.6\sd{1.9} & 16.24\sd{0.05} & 0.00\sd{0.00} \\
 & sqrt & 53\% & 5491\sd{30} & 1114.9\sd{4.2} & 414.5\sd{2.9} & 214.3\sd{3.1} & 201.3\sd{2.1} & 376.3\sd{7.9} & 16.18\sd{0.06} & 0.00\sd{0.00} \\
\bottomrule
\end{tabular}
\end{table*}

A simpler way to use taxonomic labels against the long tail is to resample the training data so that rare families appear more often, as is common in long-tailed recognition. We train Matryoshka SAEs with TopK and BatchTopK on two family-reweighted streams, in which each image is drawn with probability proportional to $n^{-1/2}$ (sqrt) or $n^{-1}$ (balanced), $n$ being the number of training images of its family, for the same number of training tokens as before (\cref{tab:suppl_reweighting}). With the training budget fixed, reweighting repeats the images of rare families and leaves many images of common families unused: one epoch uses 53\% of the training images with sqrt sampling and 36\% with balanced sampling.

\paragraph{Reweighting helps the baselines on the long tail.} Balanced sampling raises the families covered by TopK from 127.9 to 203.6 and by BatchTopK from 122.1 to 179.7, and nearly all of the gain is in long-tail families (+74.0 and +58.0); the other families and the number of family latents barely change. The gain holds on held-out images: TopK with balanced sampling keeps a reproduced latent for 183.9 families against 119.1 with natural sampling. Reconstruction on the natural distribution costs little, with FVU higher by at most 0.34 points.

\paragraph{GroupTopK still covers more.} GroupTopK trained on the natural stream still covers 1.68 times as many families as the best reweighted baseline (TopK with balanced sampling), 1.48 times as many long-tail families, 1.89 times as many other families, and has 2.69 times as many family latents. Reweighting reaches rare families only by showing their images more often, while GroupTopK gives every family its own group latents on the data as it is, so its gain extends beyond the long tail.

\paragraph{The two are complementary.} GroupTopK trained on the sqrt stream covers 72.7 more families than on the natural stream, 65.0 of them long-tail, with the same FVU, reaching 414.5 families covered and 376.3 families with a latent reproduced on validation images. On 10 images per species (Suppl.~\ref{sec:suppl_heldout}), where most long-tail families are not evaluable, reweighting adds only 4--9 families to the baselines on the validation images and 6--9 on the same number of training images, consistent with a gain concentrated in the long tail.

\providecommand{\sd}[1]{}
\begin{table}
\renewcommand{\sd}[1]{{\tiny$\,\pm$#1}}
\centering
\footnotesize
\setlength{\tabcolsep}{1.5pt}
\caption{\textbf{Number of active latents $k$.} Matryoshka SAEs with 16{,}384 latents; GroupTopK keeps $\rho = 0.375$ and $t = 1/\rho$, so its level budgets scale with $k$. FVU on 20{,}000 validation images. \textbf{Bold} marks the better activation at each $k$.}
\label{tab:suppl_k}
\begin{tabular}{@{}clcccc@{}}
\toprule
\multirow{2}{*}[-0.5ex]{$k$} & \multirow{2}{*}[-0.5ex]{Activation} & Family & \multicolumn{2}{c}{Families covered $\uparrow$} & FVU \\
\cmidrule(lr){4-5}
 & & latents $\uparrow$ & All & Long-tail & (\%) $\downarrow$ \\
\midrule
\multirow{2}{*}{32} & BatchTopK & 408.5\sd{9.5} & 128.7\sd{2.9} & 26.7\sd{3.2} & \textbf{20.78}\sd{0.04} \\
 & GroupTopK & \textbf{812.7}\sd{12.6} & \textbf{301.9}\sd{0.9} & \textbf{120.0}\sd{6.1} & 22.59\sd{0.06} \\
\addlinespace
\multirow{2}{*}{64} & BatchTopK & 367.3\sd{14.9} & 122.1\sd{1.4} & 24.3\sd{1.2} & \textbf{16.01}\sd{0.05} \\
 & GroupTopK & \textbf{1122.5}\sd{34.1} & \textbf{341.8}\sd{3.9} & \textbf{149.3}\sd{6.5} & 16.24\sd{0.05} \\
\addlinespace
\multirow{2}{*}{128} & BatchTopK & 321.7\sd{7.0} & 109.8\sd{0.7} & 20.7\sd{1.2} & \textbf{11.96}\sd{0.03} \\
 & GroupTopK & \textbf{1312.5}\sd{3.4} & \textbf{317.9}\sd{4.5} & \textbf{133.0}\sd{3.6} & 12.14\sd{0.03} \\
\bottomrule
\end{tabular}
\end{table}

\subsection{Family Labels Only}
\label{sec:suppl_family_only}

\providecommand{\sd}[1]{}
\begin{table*}[t]
\renewcommand{\sd}[1]{{\tiny$\,\pm$#1}}
\centering
\footnotesize
\setlength{\tabcolsep}{3pt}
\caption{\textbf{Family labels only.} GroupTopK with the four taxonomic levels against GroupTopK with the family level only, which gives the whole group fraction to families; each pair is trained in one job. \emph{Phylum} to \emph{Family}: latents associated at each level. \emph{Families covered}: all families and long-tail families. \emph{Probe AP}: average precision of a single latent per family on validation images (Suppl.~\ref{sec:suppl_heldout}). \textbf{Bold} marks the better of the two GroupTopK models.}
\label{tab:suppl_family_only}
\begin{tabular}{@{}lcccccccc@{\hspace{8pt}}c@{}}
\toprule
\multirow{2}{*}[-0.5ex]{Activation} & Taxon & Taxa & \multicolumn{4}{c}{Latents per level $\uparrow$} & \multicolumn{2}{c}{Families covered $\uparrow$} & Probe \\
\cmidrule(lr){4-7}\cmidrule(lr){8-9}
 & latents $\uparrow$ & covered $\uparrow$ & Phylum & Class & Order & Family & All & Long-tail & AP $\uparrow$ \\
\midrule
\multicolumn{10}{@{}l}{\textit{Standard SAE}} \\
TopK & 2655\sd{23} & 226.1\sd{3.3} & 1232\sd{11} & 517\sd{1} & 519\sd{5} & 387\sd{12} & 122.8\sd{4.7} & 26.3\sd{3.2} & 0.171\sd{0.004} \\
BatchTopK & 2629\sd{19} & 219.2\sd{3.6} & 1223\sd{16} & 520\sd{7} & 517\sd{7} & 369\sd{5} & 117.2\sd{1.6} & 23.7\sd{2.3} & 0.163\sd{0.001} \\
GroupTopK, family & 5321\sd{57} & 423.4\sd{5.6} & \textbf{2411}\sd{41} & \textbf{948}\sd{19} & 979\sd{11} & 984\sd{16} & 290.3\sd{5.4} & 113.7\sd{2.1} & 0.293\sd{0.008} \\
GroupTopK, 4 levels (Ours) & \textbf{5417}\sd{53} & \textbf{466.1}\sd{11.4} & 2379\sd{30} & 931\sd{3} & \textbf{1026}\sd{20} & \textbf{1080}\sd{8} & \textbf{329.3}\sd{12.0} & \textbf{140.7}\sd{6.8} & \textbf{0.336}\sd{0.006} \\
\addlinespace
\multicolumn{10}{@{}l}{\textit{Matryoshka SAE}} \\
TopK & 2736\sd{9} & 231.9\sd{7.2} & 1250\sd{17} & 527\sd{18} & 555\sd{5} & 403\sd{6} & 127.9\sd{6.6} & 27.0\sd{4.4} & 0.178\sd{0.003} \\
BatchTopK & 2590\sd{8} & 223.7\sd{4.3} & 1189\sd{25} & 515\sd{8} & 519\sd{10} & 367\sd{15} & 122.1\sd{1.4} & 24.3\sd{1.2} & 0.167\sd{0.002} \\
GroupTopK, family & 5549\sd{86} & 470.3\sd{11.1} & 2424\sd{25} & 930\sd{24} & 1042\sd{25} & \textbf{1153}\sd{37} & 333.5\sd{9.2} & 139.7\sd{5.5} & 0.339\sd{0.007} \\
GroupTopK, 4 levels (Ours) & \textbf{5644}\sd{3} & \textbf{484.8}\sd{6.8} & \textbf{2499}\sd{49} & \textbf{942}\sd{8} & \textbf{1080}\sd{15} & 1123\sd{34} & \textbf{341.8}\sd{3.9} & \textbf{149.3}\sd{6.5} & \textbf{0.357}\sd{0.005} \\
\bottomrule
\end{tabular}
\end{table*}

GroupTopK uses taxonomic groups at four levels. To test whether the finest level alone suffices, we train GroupTopK with the family level only, giving the whole group fraction to families, and compare it with the four-level model trained in the same job (\cref{tab:suppl_family_only}).

\paragraph{Family labels carry most of the gain.} With family labels alone, GroupTopK covers 2.48 times as many families as BatchTopK on the standard SAE and 2.73 times on the Matryoshka SAE, and 4.8--5.8 times as many long-tail families. Most of the advantage over the baselines therefore needs only the finest level of the taxonomy, so GroupTopK applies even when coarser labels are unavailable.

\paragraph{The coarser levels add coverage on the standard SAE.} On the standard SAE, the four levels cover 38.9 $\pm$ 8.0 more families than the family level alone, 27.0 $\pm$ 6.0 of them long-tail, and give 95.5 more family latents and a higher probe AP on validation images (0.336 against 0.293). On the Matryoshka SAE, every difference is within the variation across seeds, with 8.3 $\pm$ 10.4 more families covered by the four levels. One possible reason is that the Matryoshka objective already separates coarse from fine features through its nested prefixes, which leaves less for the coarser groups to add. On both SAEs, the four levels add order latents (+48 and +38), never cover fewer families, and change FVU by at most 0.17 points.

\subsection{Hyperparameter Sensitivity}
\label{sec:suppl_hyperparameters}

\begin{figure*}[t]
\centering
\includegraphics[width=\textwidth]{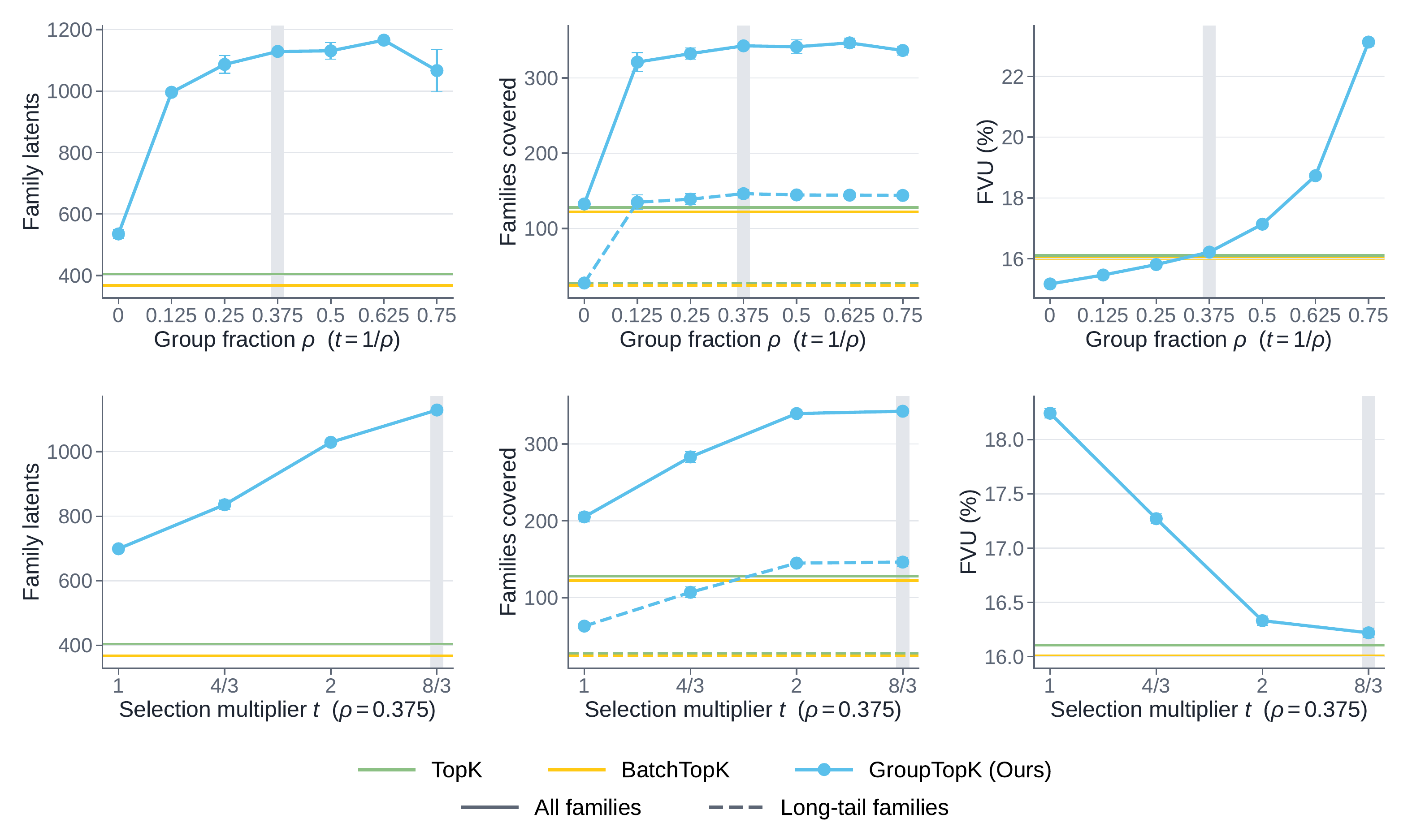}
\caption{\textbf{Sensitivity to the group fraction $\rho$ and the selection multiplier $t$.} Matryoshka SAEs with GroupTopK. Top: $\rho$ varied with $t = 1/\rho$. Bottom: $t$ varied at $\rho = 0.375$. Shaded: our setting; $\rho = 0$ and $t = 1$ are the ablations of~\cref{tab:exp_ablation}. Horizontal lines: Matryoshka SAEs with TopK and BatchTopK. Solid: all families; dashed: long-tail families. FVU is measured on 20{,}000 validation images.}
\label{fig:suppl_hyperparameters}
\end{figure*}

GroupTopK has one free hyperparameter, the group fraction $\rho$, with the selection multiplier tied to it as $t = 1/\rho$ (Suppl.~\ref{sec:impl_hyperparameters}). We vary $\rho$ with $t = 1/\rho$, vary $t$ at $\rho = 0.375$, and vary the number of active latents $k$ (\cref{fig:suppl_hyperparameters,tab:suppl_k}). $\rho = 0$ and $t = 1$ are the ablations of~\cref{tab:exp_ablation}, which remove group latent selection and group latent allocation.

\paragraph{Group fraction.} Coverage rises up to $\rho = 0.375$ and then levels off. Compared with $\rho = 0.375$, $\rho = 0.125$ covers 21.6 $\pm$ 14.0 fewer families and $\rho = 0.25$ covers 10.3 $\pm$ 4.6 fewer, while $\rho = 0.5$, $0.625$, and $0.75$ stay within the variation across seeds ($-1.2 \pm 8.5$, $+3.9 \pm 9.4$, and $-6.1 \pm 5.9$); long-tail families follow the same pattern. Beyond 0.375, a larger group fraction adds taxon latents (+123, +436, and +655) but no coverage, and it leaves fewer individual latents per patch, so reconstruction degrades quickly: FVU rises by 0.92, 2.51, and 6.91 points. We therefore use the smallest group fraction that reaches the coverage plateau, at which FVU (16.22\%) stays close to the baselines' (16.01--16.11\%). Even $\rho = 0.125$ covers 2.6 times as many families as BatchTopK.

\paragraph{Selection multiplier.} At $\rho = 0.375$, a larger $t$ helps throughout: families covered grow from 205.1 at $t = 1$ to 283.2, 339.7, and 342.7 at $t = 4/3$, $2$, and $8/3$, family latents from 699.0 to 1128.9, and FVU falls from 18.24\% to 16.22\%. Selecting more group latents and activating each on fewer of the group's patches thus improves both coverage and reconstruction, and our setting $t = 1/\rho$ is the largest value at which a group's selected group latents still fit in one patch's level budget.

\paragraph{Number of active latents.} GroupTopK keeps its advantage at every $k$ (\cref{tab:suppl_k}): it covers 2.35, 2.80, and 2.89 times as many families as BatchTopK at $k = 32$, 64, and 128, 4.5--6.5 times as many long-tail families, and has 2.0--4.1 times as many family latents. Its cost in reconstruction is largest at $k = 32$, where FVU is 1.80 points higher than BatchTopK's, and at most 0.24 points at $k = 64$ and 128.

\subsection{Selected Latents Without Labels}
\label{sec:suppl_selection}

\providecommand{\sd}[1]{}
\begin{table*}[t]
\renewcommand{\sd}[1]{{\tiny$\,\pm$#1}}
\centering
\footnotesize
\setlength{\tabcolsep}{4pt}
\caption{\textbf{Selected latents without labels.} On 10{,}000 validation images, GroupTopK encodes each patch once with the selection that uses taxonomy labels and once with the label-free per-patch TopK. For the group latents activated with labels at each level, the percentage that the label-free per-patch TopK also activates on the same image or on the same patch; \emph{by activation} weights each group activation by its value.}
\label{tab:suppl_selection}
\begin{tabular}{@{}lcccc@{\hspace{12pt}}cccc@{}}
\toprule
\multirow{2}{*}[-0.5ex]{Also active without labels (\%)} & \multicolumn{4}{c}{Standard SAE} & \multicolumn{4}{c}{Matryoshka SAE} \\
\cmidrule(lr){2-5}\cmidrule(l){6-9}
 & Phylum & Class & Order & Family & Phylum & Class & Order & Family \\
\midrule
Same image & 99.7\sd{0.0} & 98.9\sd{0.1} & 96.8\sd{0.1} & 80.4\sd{0.3} & 99.9\sd{0.1} & 99.3\sd{0.3} & 97.8\sd{0.2} & 81.3\sd{0.1} \\
Same patch & 87.6\sd{0.4} & 77.9\sd{0.9} & 62.4\sd{1.8} & 34.1\sd{0.0} & 88.7\sd{3.2} & 79.8\sd{5.2} & 69.1\sd{0.4} & 36.3\sd{0.4} \\
Same patch, by activation & 96.9\sd{0.2} & 94.8\sd{0.3} & 89.9\sd{0.8} & 69.5\sd{0.5} & 98.5\sd{0.5} & 95.7\sd{1.6} & 92.7\sd{0.3} & 75.9\sd{1.4} \\
\bottomrule
\end{tabular}
\end{table*}

GroupTopK uses taxonomy labels only to select group latents during training, while every result is measured with the label-free per-patch TopK. We examine whether the latents selected for a taxon remain active on its images without labels. We encode 10,000 validation images with the GroupTopK models of~\cref{sec:exp_main_comparison}, once with the selection that uses taxonomy labels and once with the label-free per-patch TopK, and measure how many of the group latents activated with labels are also activated without them (\cref{tab:suppl_selection}).

On the same image, the label-free per-patch TopK activates 99.7--99.9\% of these group latents at phylum, 98.9--99.3\% at class, 96.8--97.8\% at order, and 80.4--81.3\% at family. On the same patch the fraction is lower, 34.1--36.3\% at family, because a group latent is also activated on patches where it is weaker than the patch's own top latents; weighted by activation, 69.5--75.9\% of the family-level group activations are kept. Since our protocol and the sparse probe read each latent's maximum activation over the image, the latents selected for a taxon during training remain active on its images without labels.

\section{More Qualitative Results}
\label{sec:more-qualitative}

We show more latents of the Matryoshka SAE with GroupTopK, at the training seed used in~\cref{sec:exp_visualization}. Each latent is shown on its top-activating images, as in~\cref{fig:vis_examples}.

\begin{figure*}
\centering
\includegraphics[width=\textwidth]{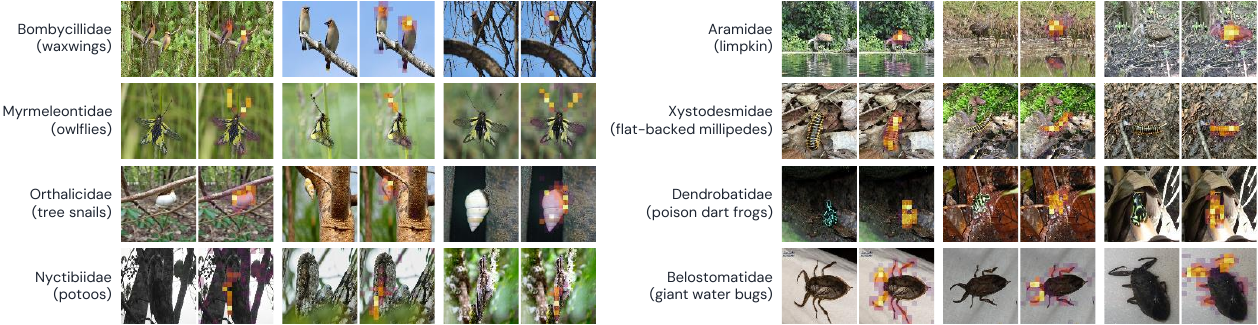}
\caption{\textbf{More long-tail families only GroupTopK covers.} Latents of ours (Matryoshka + GroupTopK) for eight families with at most two species that the baseline (Matryoshka + BatchTopK) does not cover, each on its three top-activating images; each image is shown beside the latent's activation.}
\label{fig:suppl_longtail}
\end{figure*}

\paragraph{Long-tail families.} \cref{fig:suppl_longtail} shows eight more long-tail families that GroupTopK covers and the baseline does not. As in~\cref{fig:vis_examples}a, most of these latents respond to a distinctive part of the animal rather than to the whole image: the head of the waxwing, the clubbed antennae of the owlfly, the shell edge of the tree snail, the tips of the potoo's flight feathers, and the forelegs of the giant water bug. Others respond to a characteristic color pattern: the spotted plumage of the limpkin, the yellow and black bands of the flat-backed millipede, and the black and green markings of the poison dart frog.

\begin{figure*}
\centering
\includegraphics[width=0.75\textwidth]{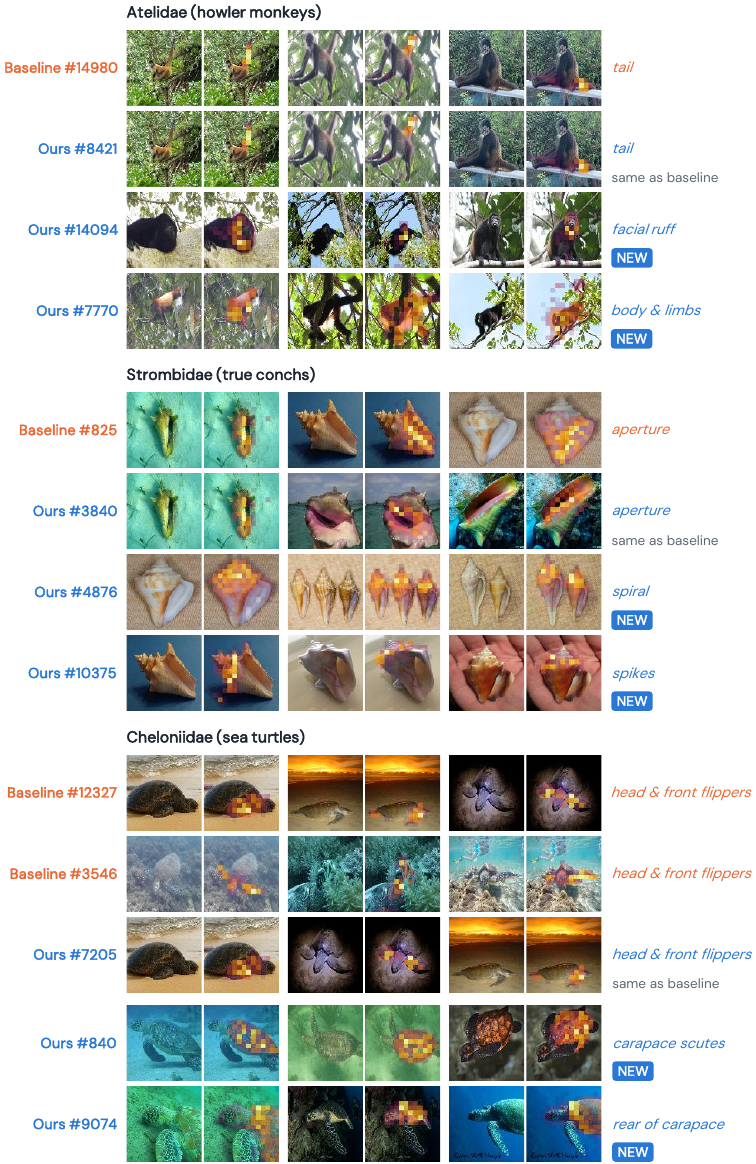}
\caption{\textbf{More latents per family.} For three families, the latents of the baseline (Matryoshka + BatchTopK) and ours (Matryoshka + GroupTopK), each on its three top-activating images of the family, shown beside the latent's activation. Our latent marked ``same as baseline'' activates on the same part as a baseline latent does; the latents marked NEW respond to parts that no baseline latent responds to. The part each latent responds to is given at the right.}
\label{fig:suppl_families}
\end{figure*}

\paragraph{More latents per family.} \cref{fig:suppl_families} shows three families in which GroupTopK learns a feature that the baseline also has, together with features that the baseline lacks, as for the hover flies in~\cref{fig:vis_teaser}. For howler monkeys, the baseline's latent responds to the tail; ours learns the same feature and two new ones, on the facial ruff and on the body and limbs. For true conchs, the baseline's latent responds to the aperture, and our new latents respond to the spiral and the spikes of the shell. For sea turtles, the baseline's two latents respond to the head and front flippers; ours learns the same features and adds two on the shell, one on the carapace scutes and one on the rear of the carapace. In each family, the new latents respond to parts that no baseline latent responds to.

\begin{figure*}
\centering
\includegraphics[width=\linewidth]{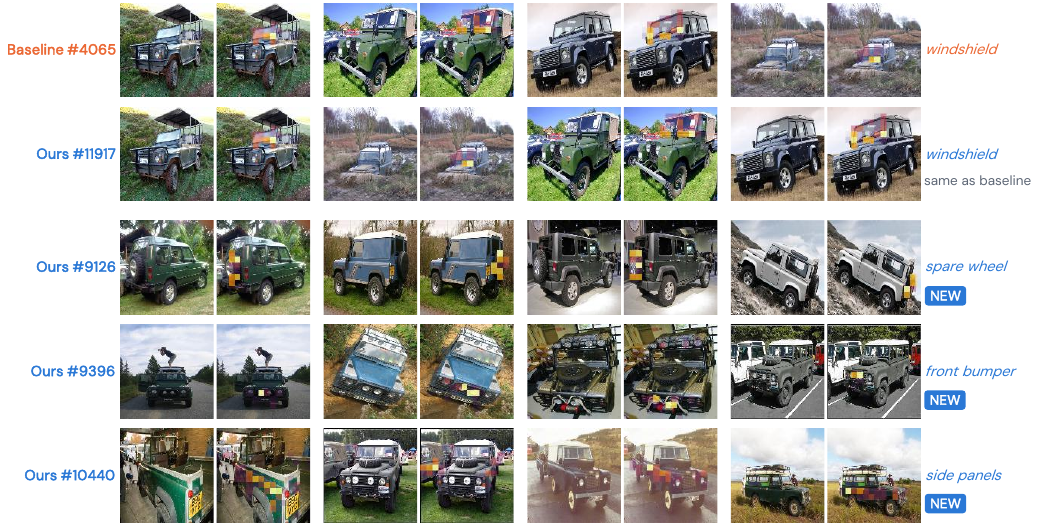}
\caption{\textbf{More latents per class on BREEDS.} Each row is one latent of a Matryoshka SAE trained on the non-living subset of BREEDS, on its four top-activating images of the ImageNet class \emph{jeep}, each shown beside the latent's activation. The baseline (Matryoshka + BatchTopK) has one latent for this class. Ours (Matryoshka + GroupTopK) learns the same feature, marked ``same as baseline'', and three new ones that respond to other parts of the vehicle.}
\label{fig:suppl_breeds}
\end{figure*}

\paragraph{BREEDS.} \cref{fig:suppl_breeds} shows the corresponding comparison on BREEDS (\cref{sec:exp_breeds}) for the ImageNet class \emph{jeep}. The baseline has one latent for this class, which responds to the windshield. Ours learns the same feature and three new ones, which respond to the spare wheel, the front bumper, and the side panels.


\end{document}